\pdfoutput=1
\documentclass[sigconf,nonacm,balance=false]{acmart}

\usepackage{tabularx}
\usepackage{mathtools}
\usepackage{algorithm}
\usepackage{algorithmic}
\usepackage{tikz}
\usetikzlibrary{arrows.meta,shapes.geometric,positioning}
\usepackage{xurl}
\usepackage[capitalize,noabbrev]{cleveref}

\newif\ifshowlogo
\showlogotrue

\newcommand{\RN}{\mathrm{RN}}
\newcommand{\RNbf}{\RN_{\mathrm{bf16}}}
\newcommand{\RD}{\mathrm{RD}}
\newcommand{\RU}{\mathrm{RU}}
\newcommand{\Fmt}{\mathbb{F}}

\newcommand{\shat}{\hat{s}}
\newcommand{\R}{\mathbb{R}}

\newcommand{\RNfp}{\RN_{\mathrm{fp32}}}
\newcommand{\Ex}{\mathrm{E}}
\newcommand{\uS}{u_{32}}
\newcommand{\uD}{u_{64}}
\newcommand{\Pmax}{P^{\max}}
\newcommand{\kc}{k_c}

\AtEndPreamble{%
  \theoremstyle{acmdefinition}%
  \newtheorem{assumption}[theorem]{Assumption}%
  \crefname{assumption}{Assumption}{Assumptions}%
  \Crefname{assumption}{Assumption}{Assumptions}}

\ifshowlogo
\AddToHookNext{shipout/foreground}{%
  \put(\dimexpr 1in+\hoffset+\oddsidemargin\relax,-\dimexpr 0.5in+0.85cm\relax){%
    \includegraphics[height=0.85cm]{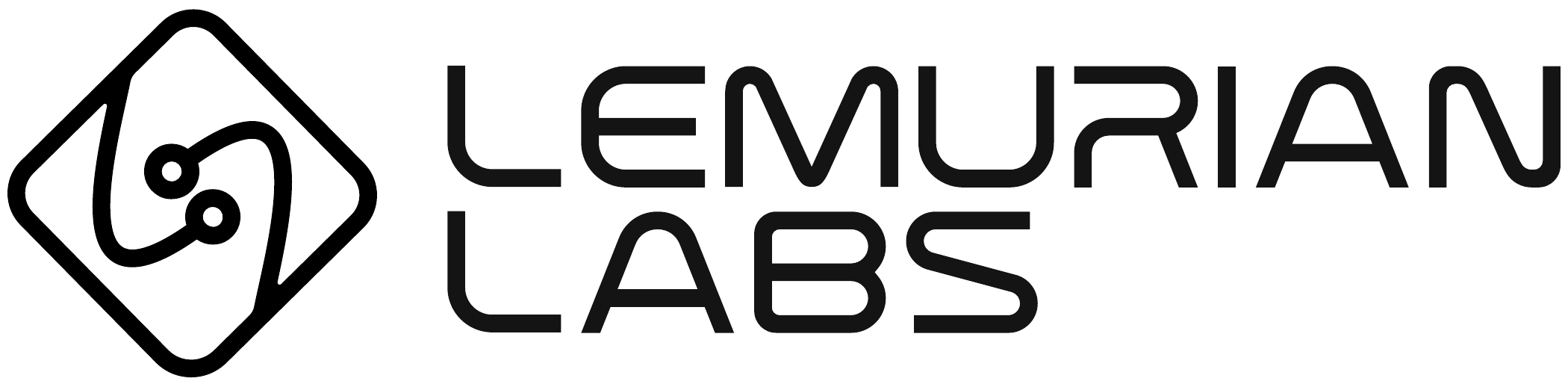}}}
\fi
\begin{document}

\title{Certunda: Certified Rounding for Bit-Identical LLM Inference Across Independent Implementations}

\author{Yunqi Zhang}
\email{yunqi@lemurianlabs.com}
\affiliation{%
  \institution{Lemurian Labs}
  \city{Toronto}
  \country{Canada}
}

\author{Vassil Dimitrov}
\email{vassil@lemurianlabs.com}
\affiliation{%
  \institution{Lemurian Labs}
  \city{Calgary}
  \country{Canada}
}

\author{Shaileshh Bojja Venkatakrishnan}
\email{bojjavenkatakrishnan.2@osu.edu}
\affiliation{%
  \institution{The Ohio State University}
  \city{Columbus}
  \country{United States}
}

\author{Shayan Hamidi Dehshali}
\email{hamididehshali.1@osu.edu}
\affiliation{%
  \institution{The Ohio State University}
  \city{Columbus}
  \country{United States}
}

\begin{abstract}
Components of large language model (LLM) systems that should compute the same function do not: a training engine that rescores reinforcement learning (RL) rollouts gets different log-probabilities than the inference engine that generated them, GPUs from different vendors and generations give different outputs, and auditors cannot tell tampering and bugs from numerical noise. Implementations add the same products in different orders, and rounding to BF16 occasionally turns a last-bit difference into a different stored value. Existing fixes, such as deterministic, batch-invariant kernels, make every component run the same kernels in the same order, which ties agreement to one implementation. We specify the result instead. Under \emph{correctly rounded inference}, every stored value is the exact result of its operation, rounded once, so any two compliant implementations produce identical bits, whatever their kernels, batching, parallelism, or GPU. Exact computation is slow, but today's FP32 results almost always round correctly already. \emph{Certified rounding} keeps fast tensor-core arithmetic, proves most outputs correctly rounded with a rigorous error bound from a validated hardware model, and recomputes the rest. For attention, an integer base-2 running maximum makes FlashAttention's BF16 probabilities independent of tiling. With Certunda, our implementation, the whole Llama-3.1-8B-Instruct model gives the same bits on NVIDIA H100 and AMD MI300X across batch sizes, tensor-parallel degrees, and decoding modes, and only 2--8\% of linear-layer outputs are recomputed. Our RL rollouts generated on MI300X and rescored on H100 agree on every log-probability, while vLLM and Hugging Face differ on more than 90\% of tokens. In small-batch decoding, certification costs 1.6--2.2$\times$ the same kernel without it, and with FP64 matrix units for larger batches, certified rounding is 6--144$\times$ faster than exact accumulation.
\end{abstract}


\maketitle

\section{Introduction}
\label{sec:intro}

LLM workloads today are not computed by one program on one kind of hardware. Reinforcement learning (RL) post-training divides each iteration between an inference engine such as vLLM~\cite{kwon2023vllm}, which generates rollouts, and a training framework, which recomputes the log-probabilities of the generated tokens and updates the policy~\cite{sheng2025hybridflow}. Production fleets mix GPU generations and vendors~\cite{zhu2026heal}. Auditors check hosted models by re-executing them on their own hardware~\cite{ong2025toploc,yao2025tao,karvonen2025difr,cankaya2026bitexact}. Teams that build new kernels, compilers, or accelerators test them against an existing framework such as PyTorch. In each case, separately developed components, running different kernels on different hardware, are expected to compute the same function.

\begin{figure*}[t]
  \centering
  \begin{tikzpicture}[
  x=0.93cm, y=0.86cm,
  font=\footnotesize,
  bnd/.style={dashed, thick, black!55},
  pt/.style={circle, fill=black, inner sep=1.3pt},
  ivA/.style={line width=2.4pt, orange!85!black, {Bar[width=7pt]}-{Bar[width=7pt]}},
  ivB/.style={line width=2.4pt, blue!70!black, {Bar[width=7pt]}-{Bar[width=7pt]}},
  lbl/.style={fill=white, inner sep=1pt, font=\footnotesize},
]
\foreach \panel/\xs in {a/0, b/9.2} {
  \begin{scope}[xshift=\xs cm*0.93]
    \draw[-{Latex[length=2mm]}] (0,0) -- (8.3,0);
    \draw[bnd] (4,-0.25) -- (4,2.35);
    \node[lbl, text=black!65] at (4,-0.95) {rounding boundary $1.00390625$};
    \node[font=\footnotesize] at (1.3,-0.38) {$\leftarrow$ rounds to $1.0$};
    \node[font=\footnotesize] at (6.7,-0.38) {rounds to $1.0078125$ $\rightarrow$};
    \draw[dotted, black!60] (4.6,0) -- (4.6,1.95);
    \node[star, star points=5, star point ratio=2.2, fill=black, inner sep=1.1pt] at (4.6,0) {};
    \node[lbl, anchor=west] at (4.68,0.20) {$s$ (exact)};
    \node[anchor=east] at (0,0.95) {A};
    \node[anchor=east] at (0,1.75) {B};
  \end{scope}
}

\node[anchor=west, font=\small\bfseries] at (0,2.75) {(a) Today: the addition order decides the rounding};
\node[pt] at (3.6,0.95) {};
\node[lbl, anchor=east] at (3.45,0.95) {$\shat_A$ stores $1.0$};
\node[pt] at (5.6,1.75) {};
\node[lbl, anchor=west] at (5.75,1.75) {$\shat_B$ stores $1.0078125$};
\node[font=\footnotesize] at (4,-1.55) {Outputs: $1.0$ vs.\ $1.0078125$ \quad \textcolor{red!75!black}{\textbf{mismatch}}};

\begin{scope}[xshift=9.2cm*0.93]
  \node[anchor=west, font=\small\bfseries] at (0,2.75) {(b) Certified rounding: certify, then round};
  \draw[ivA] (2.4,0.95) -- (4.8,0.95);
  \node[pt] at (3.6,0.95) {};
  \node[lbl, anchor=west, align=left] at (4.95,0.95) {boundary inside:\\recompute $\to 1.0078125$};
  \draw[ivB] (4.4,1.75) -- (6.8,1.75);
  \node[pt] at (5.6,1.75) {};
  \node[lbl, anchor=west, align=left] at (6.95,1.75) {certified:\\$1.0078125$};
  \node[font=\footnotesize] at (4,-1.55) {Outputs: $1.0078125$ and $1.0078125$ \quad \textcolor{green!45!black}{\textbf{identical}}};
\end{scope}
\end{tikzpicture}
  \Description{Two number lines near the BF16 value 1.0 with a dashed vertical line at the rounding boundary 1.00390625. In panel (a), engine A's FP32 sum lies just left of the boundary and is stored as 1.0, while engine B's lies just right and is stored as 1.0078125. In panel (b), each engine accumulates so that it can bound its error and draws an interval guaranteed to contain the exact sum. A's interval crosses the boundary, so A recomputes, and B's does not. Both store 1.0078125.}
  \caption{Why outputs differ today, and how certified rounding makes them agree. Schematic, not to scale, with values near $1.0$ in BF16. \textbf{(a)}~Two engines accumulate the same products in different orders. Their FP32 sums $\shat_A$ and $\shat_B$ differ by a few FP32 units in the last place but fall on opposite sides of the BF16 rounding boundary, so the stored outputs differ by one BF16 ulp ($2^{16}$ FP32 ulps). \textbf{(b)}~Each engine accumulates so that it can bound the error of its sum, which gives an interval guaranteed to contain the exact sum $s$. Engine~B's interval lies on one side of the boundary, so its rounding is certain. Engine~A's interval contains the boundary, so A recomputes this output more precisely. Both store $\RNbf(s)$, without coordinating.}
  \label{fig:overview}
\end{figure*}
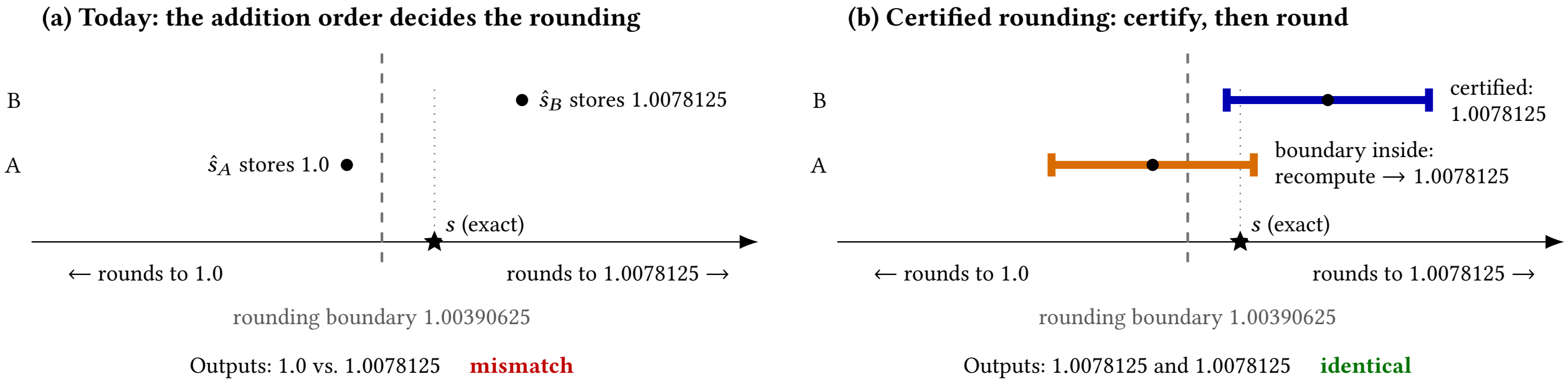

Unfortunately, they do not. The same model, given the same input, produces different outputs at a different batch size, with a different number of GPUs, with a different attention backend, or on a different GPU, even under greedy decoding~\cite{yuan2025understanding,he2025defeating}. On GPUs from different vendors, the same model can give different logits even with the same weights and inputs~\cite{fuadi2026crova}. In RL post-training, disagreement between the rollout engine and the training engine turns nominally on-policy training into off-policy training. This \emph{training-inference mismatch} has been linked to unstable training~\cite{yao2025offpolicy,qi2025fp16,zhang2025tbik}, and Zhong et al.\ report that small token-level numerical disagreements alone can cause training collapse~\cite{zhong2026vexact}. In auditing, a verifier cannot tell tampering apart from numerical noise, so verification schemes accept outputs within a tolerance~\cite{ong2025toploc,yao2025tao,karvonen2025difr}, and per-layer tolerance checks do not compose: errors that each stay within tolerance can steer a model's output~\cite{zamir2026note}. In system development, the reference itself is not fixed: widely used frameworks do not specify the bits of their results, and PyTorch does not guarantee reproducible results across releases, platforms, or CPU and GPU~\cite{pytorch2026reproducibility}. Tests therefore have to accept outputs within a tolerance~\cite{pytorch2026testing}, and a difference within it passes whether it comes from rounding or from a bug. Which outputs to treat as the gold standard is a question that we face in our own engineering work, and it is one of the reasons for this paper.

\paragraph{Root cause.} LLM kernels multiply BF16 values exactly, accumulate the products in roughly FP32 precision (``roughly'' because they are not IEEE FP32 additions, \cref{sec:bg-tc}), and round each output to BF16 when they write it to memory~\cite{zhu2026heal}. Implementations that batch, tile, split, or fuse a computation differently add the same products in different orders, so their FP32 results differ in the last few bits. Rounding to BF16 usually hides the difference. It survives only when the exact result lies close to a BF16 \emph{rounding boundary}, the midpoint between two adjacent BF16 values: one implementation rounds up and the other rounds down (\cref{fig:overview}a). The discrepancy then propagates through all later layers and, under autoregressive decoding, into every later token.

\paragraph{Agreement today is tied to an implementation.} Existing systems obtain bit-identical results by making every component perform the same sequence of floating-point operations: batch-invariant and tensor-parallel-invariant kernels~\cite{he2025defeating,sglang2025deterministic,zhang2025tbik,deepseek2026v4}, reproducible operator libraries~\cite{arun2025verde,xie2025repdl,cooper2026reprofuse}, and compiler-level descriptors of the reduction order~\cite{yang2026taming}. A complementary line reproduces one implementation's exact arithmetic elsewhere, by emulating tensor cores or a whole inference stack on a CPU~\cite{badash2026hawkeye,cankaya2026bitexact}. Both approaches tie agreement to a particular implementation: every party must run the same kernels, or know and emulate exactly what the other party ran. This is costly when components evolve independently, when vendor libraries change their kernels between versions~\cite{yang2026taming}, and when hardware differs across vendors, where portability remains open~\cite{cooper2026reprofuse}. Raising the precision of intermediate values makes disagreements rarer but does not eliminate them~\cite{yuan2025understanding,zhu2026heal,qi2025fp16}. Exact (Kulisch) accumulation~\cite{kulisch2013computer} eliminates them but is slow: one exact-accumulation kernel is about $320\times$ slower than cuBLAS in FP32 on a $1024\times4096\times1024$ matrix multiplication~\cite{dettrain2026}, and RepDL fixes the order of its reductions because order-independent summation was judged too inefficient for deep learning~\cite{xie2025repdl}. On the GPUs we evaluate, the exact long-accumulator kernel we built as a baseline is 15--24$\times$ slower than the vendor's BF16 kernel in small-batch decoding and 446--1{,}940$\times$ slower in prefill (\cref{sec:eval-cost}).

\paragraph{Correctly rounded inference.} We take a different route: instead of fixing \emph{how} values are computed, we fix \emph{what} they must be. Under \emph{correctly rounded inference}, every value stored at an operation boundary must equal the exact result of the operation on its inputs, rounded once to its storage format, at rounding points fixed by the model's compute graph. IEEE~754 gives this guarantee for individual additions and multiplications~\cite{ieee754-2019}, and we lift it to whole LLM operations such as matrix multiplications and attention. Most operations in today's inference are single IEEE operations and already satisfy it. Only reductions, tensor-core accumulation, and approximate functions need new implementations (\cref{sec:spec}). Because the specification does not mention any order of operations, any two compliant implementations produce identical bits, however they batch, tile, fuse, or parallelize the computation, and on whatever hardware (\cref{sec:spec}). Components share a short specification instead of code. An auditor gets an exact target: re-execution on any hardware can demand bitwise equality.

\paragraph{Certified rounding.} Our key observation is that computing every sum exactly is almost never necessary. BF16 keeps 8 significant bits, while tensor cores accumulate with about 24, so today's FP32 result already rounds to the correct BF16 value unless the exact sum lies within the accumulation error of a rounding boundary. The difficulty is to \emph{prove} this cheaply for each output. A worst-case bound on today's accumulation is far too loose: it must assume that every one of hundreds of instruction-level roundings errs in the same direction. On real activations of Llama-3.1-8B-Instruct, such a bound fails to certify 92--100\% of the outputs on H100 and 40--96\% on MI300X, although that accumulation's FP32 result rounds incorrectly for only 0.02--0.8\% of them, depending on the GPU (\cref{sec:naive}).
\emph{Certified rounding} closes this gap without giving up tensor cores. Each output is accumulated in chunks of one tensor-core instruction, starting from zero, and the chunk results are combined with error-free transformations (TwoSum), so the rounding errors of the combination are captured instead of accumulated. What remains is the error inside each instruction, which we bound with a model of the hardware's alignment and truncation~\cite{badash2026hawkeye,khattak2025tensorcores,xie2025mmasim} that we validate on both vendors' GPUs. Each output's interval is then checked against the BF16 rounding boundaries. Certified outputs are stored, and the few that cannot be certified are recomputed in FP64 and, in the rarest cases such as exact ties, exactly.
Certified outputs agree across implementations without any coordination, because each is the correct rounding of the same exact value. The certificate is not tied to FP32 arithmetic: on GPUs with fast FP64 matrix units, an FP64-first instance computes each output in FP64 and certifies it with a worst-case bound, which FP64's 29 additional mantissa bits make tight. Both instances store the correctly rounded value, so an implementation can use the FP32-first instance where it is faster, in memory-bound decoding and on GPUs with little FP64 throughput, and the FP64-first instance elsewhere, without changing a single output bit.

\paragraph{Attention.} Today's attention kernels round probabilities to BF16 relative to a running maximum that depends on tiling, so even their rounding points move with the implementation. We keep FlashAttention's structure, including BF16 probabilities on tensor cores, and change what the probabilities are: keeping the running maximum as an integer in base~2 makes each probability's BF16 rounding independent of the tiling, because rounding commutes with powers of two (\cref{sec:attention}). Probabilities and outputs are then certified like matrix-multiplication outputs, from compensated chunks. The rare uncertain probabilities are resolved exactly, and uncertain outputs are recomputed in FP64 and, almost never, exactly.

\paragraph{Results.}
We implemented the specification, certified rounding, and certified attention in \emph{Certunda}.\footnote{We coined \emph{Certunda} by blending the Latin words \emph{certus} (certain) and \emph{rotunda} (round).}
On real activations of Llama-3.1-8B-Instruct (\cref{sec:eval}), the FP32-first instance leaves 2.0--4.6\% of linear-layer outputs uncertified on H100 and 3.5--7.8\% on MI300X, and after its FP64 tier, only 390 of the $3.1\times10^{9}$ outputs per GPU are left for the exact tier. No bound was violated on any of the billions of real outputs or in $3.0\times10^{9}$ synthetic chunk tests, randomized and adversarial, on the two GPUs (and $1.8\times10^{9}$ more for MI300X's products-aligned bound). Every linear layer is bit-identical across H100 and MI300X, batch compositions, split sums, chunk sizes, and the two instances, in $2.5\times10^{10}$ comparisons, while production BF16 kernels differ in 0.2\% of outputs across the GPUs and in 35--57\% under split sums. For attention, 0.4--0.7\% of probabilities and 2.7\% (H100) and 4.8\% (MI300X) of output components need recomputation. The FP32-first prototype costs 1.6--2.2$\times$ the same kernel without the certificate in small-batch decoding and 5.5--6.3$\times$ in prefill. On both GPUs the FP64-first instance is faster for 64 or more rows per matrix multiplication (\cref{sec:eval-cost}). Using the faster instance, certified rounding is 6--7$\times$ faster than exact accumulation, which also gives the same bits, in small-batch decoding and 40--144$\times$ faster with 64 or more rows.
Certified rounding is therefore already practical where bit-identical results matter more than speed and the components involved cannot all run one engine: testing new kernels, compilers, and accelerators against a reference without tolerances, letting an auditor recheck a computation with an implementation of its own, and keeping an RL trainer in exact agreement with its rollout engine (\cref{sec:discussion}).
The whole model, from token IDs to logits, matches the correct rounding at every rounding point on both GPUs and gives the same bits across the GPUs, batch sizes, split sums, decoding modes, and real tensor parallelism on two GPUs of each vendor. Our rollouts generated on MI300X and rescored on H100 agree on all 3,584 log-probabilities, while vLLM and Hugging Face differ on 93--96\% of the tokens for the same questions (\cref{sec:eval-stretch}).

\paragraph{Contributions.} To our knowledge, this paper is the first to:
\begin{itemize}
  \item specify floating-point LLM inference by its results instead of its operations: under \emph{correctly rounded inference}, independent implementations agree bit for bit without sharing kernels or knowing each other's arithmetic, while every operation that is already deterministic stays unchanged (\cref{sec:spec}).
  \item prove, output by output, that matrix multiplications on tensor cores round correctly to BF16: \emph{certified rounding} bounds the tensor cores' own rounding with a hardware model that we validate on both vendors' GPUs and recomputes only the outputs it cannot prove, with extensions to split sums across GPUs and an FP64-first instance that can be mixed with it per matrix multiplication (\cref{sec:certify}).
  \item specify attention whose result is independent of tiling, key-value splits, and the GPU while keeping FlashAttention's structure, using an integer base-2 running maximum and certified rounding, and obtain the same bits in every configuration we tested (\cref{sec:attention}).
  \item run a whole BF16 model, including attention, normalization, and activations, in which every stored value equals the correct rounding of its operation, so that the model gives the same bits on NVIDIA and AMD GPUs, and obtain bit-identical linear layers from two implementations with different arithmetic and no shared code (\cref{sec:eval}).
\end{itemize}
We also show that RL rollouts generated on one vendor's GPUs and rescored on the other's agree on every log-probability (\cref{sec:eval-stretch}). We measure the cost of both instances against exact accumulation and explain it with a cost model (\cref{sec:eval-cost}).

\paragraph{Scope.} This paper evaluates every linear layer of an 8B-parameter model on real activations, measures the certification rates of our attention design on real activations, and implements the attention kernel, and the whole model, at reference speed. It does not claim production-optimized kernels. We report a prototype's cost and an analytical cost model. Non-numerical sources of disagreement, such as different sampling code or quantized KV caches, are outside its scope (\cref{sec:discussion}).

\section{Background and Motivation}
\label{sec:background}

\subsection{Floating-Point Accumulation in LLM Kernels}
\label{sec:bg-fp}

A floating-point format with $p$ significant bits represents a real number to within a relative error of $u = 2^{-p}$ under round-to-nearest. BF16 has $p = 8$, FP32 $p = 24$, and FP64 $p = 53$. In an LLM kernel, BF16 operands are multiplied, the products are accumulated in roughly FP32 precision, and each result is rounded to BF16 on its way to memory~\cite{zhu2026heal}. A BF16 value is $\pm m \cdot 2^{e}$ with an integer $m < 2^8$, so the product of two BF16 values is an integer below $2^{16}$ times a power of two. Products are therefore exact, and all errors come from the additions and from the final rounding to BF16.

These errors depend on the order of the additions, which is chosen by each implementation and varies with the batch size, the kernel's tiling, split-K decisions, the number of GPUs, and the GPU model~\cite{he2025defeating,yuan2025understanding,cankaya2026bitexact}.

\subsection{Tensor-Core Arithmetic Is Not IEEE 754 Addition}
\label{sec:bg-tc}

Matrix units do not perform a sequence of IEEE~754 additions. Measurements of NVIDIA tensor cores show that each internal step of an instruction aligns a group of products (and the incoming accumulator) to the largest exponent among them, keeps a fixed number of bits, truncates the bits shifted out, sums the kept bits exactly, and truncates the sum to FP32~\cite{fasi2021numerical,badash2026hawkeye,khattak2025tensorcores}. The number of products combined per alignment step and the width of the window differ across generations: Ampere combines the accumulator and eight products, then the next eight, with a 24-bit window, while Hopper combines all sixteen products of an instruction in one step with a 25-bit window after the leading bit (26 bits in our convention, \cref{sec:hw-model})~\cite{badash2026hawkeye}. AMD matrix cores follow their own designs~\cite{xie2025mmasim}. As a result, even one instruction can give different results on different GPUs: the FP16 dot product $[65504, 1, -65504, 1]\cdot[1, 0.001, 1, 0.001]$ evaluates to $0$ on an L40S and to $0.0020$ on an A100~\cite{badash2026hawkeye}. Any error bound for tensor-core accumulation must account for truncation and for this block structure. \Cref{sec:hw-model} makes this precise.

\subsection{Why Outputs Differ, and Why It Matters}
\label{sec:bg-why}

Rounding to BF16 amplifies tiny differences near a rounding boundary. Suppose two implementations compute the FP32 sums just below and just above $1.00390625$ ($1.00390613$ and $1.00390637$) for the same exact sum. The BF16 rounding boundary between $1.0$ and $1.0078125$ is $1.00390625$, so they store $1.0$ and $1.0078125$: a difference of $2.38\times10^{-7}$ becomes $0.0078$, about $33{,}000$ times larger.

Attention is affected twice. FlashAttention-style kernels~\cite{dao2022flashattention,dao2024flashattention2} round probabilities to BF16 relative to a running maximum that depends on tiling. In our emulation of this arithmetic for one query and four keys, changing the tile size alone changes the output (\cref{tab:attn-example}), and the single-tile result is not even the correctly rounded value. Rounding a probability to BF16 introduces a relative error of up to $2^{-8}$, comparable to the spacing between BF16 outputs.

\begin{table}[t]
  \centering
  \caption{FlashAttention-style arithmetic, one query and four keys (BF16 roundings of the scores $0.965, -0.477, 1.914, -0.400$ and values $0.0243, 1.547, 0.547, -0.504$), emulated with BF16 probabilities and FP32 accumulation. Only the key-tile size changes.}
  \label{tab:attn-example}
  \small
  \begin{tabular}{@{}lr@{}}
    \toprule
    Computation & Output \\
    \midrule
    Tile size 4 & 0.412109375 \\
    Tile size 2 & 0.41015625 \\
    Tile size 1 & 0.41015625 \\
    Exact value & 0.4108769\ldots \\
    Correctly rounded (BF16) & 0.41015625 \\
    \bottomrule
  \end{tabular}
\end{table}

\begin{figure*}[t]
  \centering
  \includegraphics[width=0.85\textwidth]{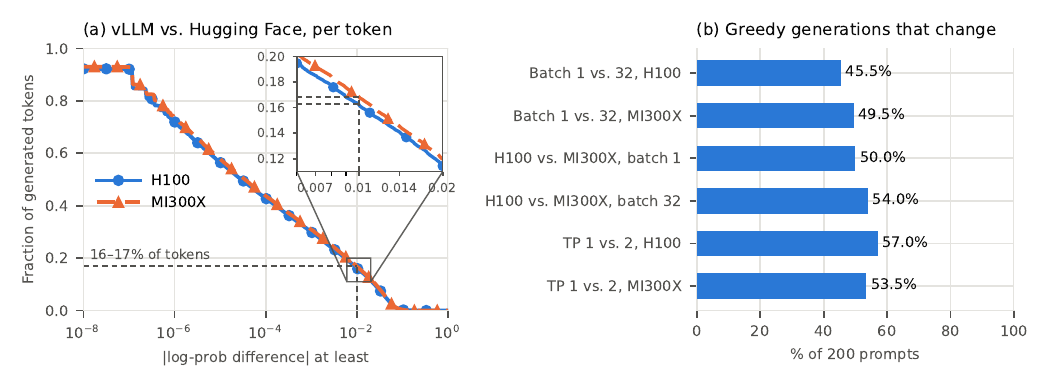}
  \Description{Left: two nearly identical decreasing curves, for H100 and MI300X, of the fraction of generated tokens whose log-probability differs between vLLM and Hugging Face by at least a given amount: 92 to 95 percent differ at all, 16 to 17 percent by more than 0.01, and none by more than 0.25. Dashed lines mark a difference of 0.01 and the share of tokens that reach it, and an inset magnifies that region, where the MI300X curve lies slightly above the H100 curve. Right: horizontal bars of the share of greedy generations that change: batch size 1 versus 32, 45.5 percent on H100 and 49.5 percent on MI300X; H100 versus MI300X, 50 percent at batch size 1 and 54 percent at batch size 32. Tensor-parallel degree 1 versus 2 at batch size 1: 57 percent on H100 and 53.5 percent on MI300X.}
  \caption{Llama-3.1-8B-Instruct on 200 GSM8K questions with vLLM. (a) Fraction of generated tokens whose log-probability, recomputed with Hugging Face Transformers, differs from that of vLLM by at least a given amount (batched generation, batch size 1 gives nearly the same curves). Dashed lines: a difference of 0.01, which 16.3\% (H100) and 16.9\% (MI300X) of the tokens reach. The inset magnifies this region. (b) Greedy generations whose token sequences differ when only the batch size, the GPU, or the tensor-parallel degree changes.}
  \label{fig:motivation}
\end{figure*}

\paragraph{Consequences.} In RL post-training, the policy update weighs each token by the ratio of the training engine's and the rollout engine's probabilities, so when the engines disagree, nominally on-policy training becomes off-policy~\cite{yao2025offpolicy,qi2025fp16}.
Production stacks disagree in practice. We generated greedy responses to 200 GSM8K questions with vLLM~\cite{kwon2023vllm} and Llama-3.1-8B-Instruct, and recomputed the log-probability of every generated token with Hugging Face Transformers, as an RL trainer does: in BF16 with its default SDPA attention, one sequence per forward pass, and \texttt{log\_softmax} of the logits cast to FP32. RL trainers that train with PyTorch FSDP~\cite{zhao2023fsdp}, such as verl~\cite{sheng2025hybridflow} and TRL~\cite{vonwerra2020trl}, load the policy as a Transformers model and shard it with FSDP, which gathers the full weights of each block before computing it, so they run the same model code, though they replace parts of it with their own kernels, for example for packed sequences or fused log-probabilities. On an H100 and on an MI300X alike, 92--95\% of the tokens receive a different log-probability, and for one token in six the two probabilities differ by more than 1\% (\cref{fig:motivation}a). The engine does not even agree with itself: changing only the batch size from 1 to 32 changes 46--50\% of the greedy generations, and moving to the other GPU changes about half of them (\cref{fig:motivation}b). The generations typically diverge after about 50 to 60 tokens.
Changing only the tensor-parallel degree from 1 to 2 changes 47--57\% of them on H100 and 54\% on MI300X (\cref{fig:motivation}b).

\section{Correctly Rounded Inference}
\label{sec:spec}

\subsection{Where Implementations Diverge}
\label{sec:spec-diverge}

Most of today's inference is already deterministic. A single IEEE~754 operation (addition, subtraction, multiplication, division, square root, fused multiply-add, or a conversion between formats) returns the correctly rounded result of its exact inputs, so every compliant processor produces the same bits~\cite{ieee754-2019}. Implementations diverge for only three reasons: \emph{reductions} whose order differs between kernels, batch sizes, and devices; \emph{tensor-core accumulation}, which is not IEEE arithmetic and differs between GPU generations and vendors~\cite{badash2026hawkeye,khattak2025tensorcores,xie2025mmasim}; and \emph{approximate functions}, such as exponentials, reciprocal square roots, and trigonometric functions, whose implementations differ between GPUs and math libraries~\cite{cankaya2026bitexact}. Compilers add a fourth, avoidable source by changing the sequence of IEEE operations, for example by contracting a multiplication and an addition into one fused multiply-add.

Our specification therefore keeps the reference implementation's sequence of operations and rounding points, and changes only the operations of these three kinds.

\subsection{Our Specification}
\label{sec:spec-def}

A model's compute graph is a sequence of operations. Each operation $f$ maps its inputs to a real-valued result and is annotated with an output format $\Fmt$, such as BF16 or FP32. We write $\RN_{\Fmt}$ for rounding to the nearest element of $\Fmt$, with ties to even.

\begin{definition}[Correctly rounded operation]
\label[definition]{def:cr-op}
An implementation of an operation $f$ with output format $\Fmt$ is \emph{correctly rounded} if, for every admissible input $x$, each output entry equals $\RN_{\Fmt}(f(x))$, where $f(x)$ is evaluated in exact real arithmetic.
\end{definition}

\begin{definition}[Specification; correctly rounded inference]
\label[definition]{def:spec}
A \emph{specification} is a compute graph in which every operation is either (a) a single IEEE~754 operation in a stated format, or (b) an operation specified as correctly rounded, such as a reduction, a matrix multiplication, attention, or a non-elementary function. An implementation performs \emph{correctly rounded inference} if it performs every operation of kind (a) exactly as stated, without reassociation or contraction, and every operation of kind (b) as a correctly rounded operation.
\end{definition}

IEEE operations are correctly rounded by definition, so both kinds yield a single well-defined value for given inputs. For operations of kind (b), a result that rounds to zero is $+0$, whatever the sign of the exact value, and a result that rounds beyond the largest finite value is $\pm\infty$ with the sign of the exact value, as in IEEE~754. Inputs are finite.

\begin{proposition}[Bit-identical outputs]
\label[proposition]{prop:bitidentical}
Let $\mathcal{I}_1$ and $\mathcal{I}_2$ be two implementations of the same specification that both perform correctly rounded inference. Given bit-identical weights and identical token IDs and positions, they produce bit-identical values at every rounding point, and therefore bit-identical logits.
\end{proposition}

\begin{proof}
By induction over the operations in topological order. The inputs to the first operation are identical by assumption. If the inputs $x$ to an operation $f$ are identical in $\mathcal{I}_1$ and $\mathcal{I}_2$, both produce $\RN_{\Fmt}(f(x))$, a single well-defined value, so the inputs to every later operation are identical too.
\end{proof}

\Cref{prop:bitidentical} requires nothing about accumulation order, batch composition, kernel fusion, the number of GPUs, or the hardware vendor. It does require that both implementations follow the \emph{same} specification. Implementations that round at different points compute different functions, and no numerical technique can reconcile them.

\subsection{What the Specification Fixes and What It Leaves Free}
\label{sec:spec-free}

The specification constrains \emph{what} is computed, not \emph{how}: kernels may batch, tile, fuse, reorder, or partition a correctly rounded operation freely, and three rules keep them compliant:
\begin{itemize}
  \item \textbf{No implicit contraction or fast math.} Compilers can only fuse a multiplication and an addition into a fused multiply-add where the specification says so,\footnote{CUDA's compiler and Triton contract by default, and both can turn contraction off.} and must not flush subnormals to zero, use approximate division, or truncate inputs to TF32.
  \item \textbf{Fused kernels reproduce every rounding point.} A kernel that fuses several specified operations must round in registers wherever the specification places a rounding point, even if it never writes the value to memory.
  \item \textbf{No extra rounding of partial results.} Split-K and tensor-parallel partial sums are combined without rounding to BF16 (\cref{sec:tiers}).
\end{itemize}

\Cref{prop:bitidentical} also assumes identical attention masks and inputs passed as token IDs, never as text, no batch-dependent mathematics (such as per-batch activation-quantization scales or routing capacity limits), fixed tie-breaking for discrete choices, rounding points that do not depend on tiling, and valid error bounds. Any approach to bit-identical results needs the same masks and token IDs, batch-independent mathematics, and fixed tie-breaking, just as it needs the same weights. The last two conditions are met here: \cref{sec:attention} makes attention's rounding points independent of tiling, and the error bounds of \cref{sec:certify} are validated on both GPUs (\cref{sec:eval-bounds}).

\subsection{Our Specification for Llama Models}
\label{sec:spec-llama}

\Cref{tab:llama-spec} lists every operation of a Llama-architecture forward pass, the result we specify, and how an implementation meets it. Wherever the Hugging Face reference applies a sequence of IEEE operations, we keep that sequence and its rounding points, so these operations need no change at all. For example, RMSNorm multiplies its BF16 input by an FP32 scale, rounds to BF16, and then multiplies by the BF16 weight. The gated MLP rounds the SiLU result to BF16 before multiplying, and rotary embedding rounds each of its two products ($q \cdot \cos$ and $\tilde q \cdot \sin$, where $\tilde q$ is \texttt{rotate\_half}$(q)$) and their sum. Hugging Face evaluates such BF16 products and sums in FP32 and rounds the result to BF16. For two BF16 operands this equals rounding the exact result once: the FP32 product is exact unless it underflows, and then it cannot fall on a BF16 midpoint, and FP32 has enough bits for sums ($24 \ge 2 \cdot 8 + 1$~\cite{figueroa1995double}). Fused kernels that round these steps only once must add the intermediate roundings.

\begin{table*}[t]
  \centering
  \caption{Specification of a Llama forward pass and how each operation is met. IEEE~754 operations are correctly rounded by definition and need no change.}
  \label{tab:llama-spec}
  \footnotesize
  \begin{tabularx}{\textwidth}{@{}>{\raggedright\arraybackslash}p{3.4cm} >{\raggedright\arraybackslash}X >{\raggedright\arraybackslash}p{6.2cm}@{}}
    \toprule
    Operation & Specified result & How it is met \\
    \midrule
    Embedding & Copy of a BF16 row & Exact \\
    RMSNorm: mean of squares & $v = \RNfp\bigl((\sum_i x_i^2)/d\bigr)$ & Exact integer sum: BF16 squares are exact, and $d$ is a power of two in Llama~3.1 \\
    RMSNorm: $+\,\varepsilon$ & $t = \RNfp(v + \varepsilon)$, $\varepsilon$ an FP32 constant & IEEE~754 \\
    RMSNorm: reciprocal square root & $r = \RNfp(1/\sqrt{t})$ & Estimate, then an exact test of the rounding (\cref{lem:rsqrt}) \\
    RMSNorm: scaling & $y = \RNbf(\RNfp(x \cdot r))$, then $\RNbf(g \cdot y)$ & IEEE~754, as Hugging Face \\
    Projections and LM head & $\RNbf$ of the exact dot product & Certified rounding (\cref{sec:certify}) \\
    Rotary tables & Angle $\RNfp(p \cdot f_i)$ with shipped FP32 frequencies $f_i$, then $\RNbf(\cos)$, $\RNbf(\sin)$ of that angle & IEEE~754 angle and correctly rounded tables, precomputed \\
    Rotary rotation & $\RNbf(\RNbf(q \cdot \cos) + \RNbf(\tilde q \cdot \sin))$ & IEEE~754, as Hugging Face \\
    Attention & $\RNbf$ of an average weighted by BF16 probabilities (\cref{def:attn-spec}) & Integer running maximum and certified rounding (\cref{sec:attention}) \\
    Residual addition & $\RNbf(a + b)$ & IEEE~754 \\
    SiLU & $\RNbf(\mathrm{SiLU}(g))$ & Table of all $2^{16}$ correctly rounded values \\
    Gated product & $\RNbf(a \cdot u)$ & IEEE~754 \\
    Tensor-parallel sums & Same as on one GPU & Unrounded partial sums, split-sum bound (\cref{prop:split}) \\
    Log-probabilities & $\RNfp\bigl(\ell_t - \ln \sum_j e^{\ell_j}\bigr)$ from BF16 logits & Certified, with more than FP32 precision inside (\cref{lem:logprob}) \\
    Sampling & A specified algorithm and counter-based random numbers & Exact, ties broken by lowest index \\
    \bottomrule
  \end{tabularx}
\end{table*}

Four choices deserve comment. The \emph{mean of squares} has exact terms and few of them, so an exact integer sum is cheaper and simpler than certification. The \emph{reciprocal square root} admits an exact rounding test.

\begin{lemma}[Rounding of reciprocal square roots]
\label[lemma]{lem:rsqrt}
Let $t > 0$ be an FP32 value and $m > 0$ a rational number. Then $1/\sqrt{t} > m$ if and only if $m^2 t < 1$.
\end{lemma}

An implementation computes a candidate $r$ (we round an FP64 estimate to FP32), then decides between $r$ and its neighbors by evaluating the sign of $m^2 t - 1$ exactly at the midpoints $m$ between them, with integers or with one FP64 fused multiply-add, whose sign is exact here. For \emph{rotary embeddings}, the reference computes frequencies with a power function and angles in FP32. We ship the reference's FP32 frequencies with the model and specify the FP32 angle, which keeps the computation used in training, and we tabulate correctly rounded cosines and sines in advance, as engines already do with their cosine caches. \emph{Log-probabilities} are an FP32 output of a transcendental reduction, so certifying them requires more than FP32 precision internally. This is one of the few places where we use wider arithmetic, on work that is negligible next to the matrix multiplications.

\begin{lemma}[Log-probabilities are never rounding boundaries]
\label[lemma]{lem:logprob}
For BF16 logits $\ell_1, \ldots, \ell_V$ with $V \ge 2$ and any index $t$, the value $\ell_t - \ln \sum_j e^{\ell_j}$ is irrational.
\end{lemma}

Every FP32 rounding boundary is rational, so rising-precision evaluation of a log-probability always terminates (\cref{app:proofs}).
\Cref{tab:rounding-points} lists every rounding point of Llama-3.1-8B-Instruct with its format, its specified result, and the Hugging Face operation that rounds at the same point.

\section{Certified Rounding}
\label{sec:certify}

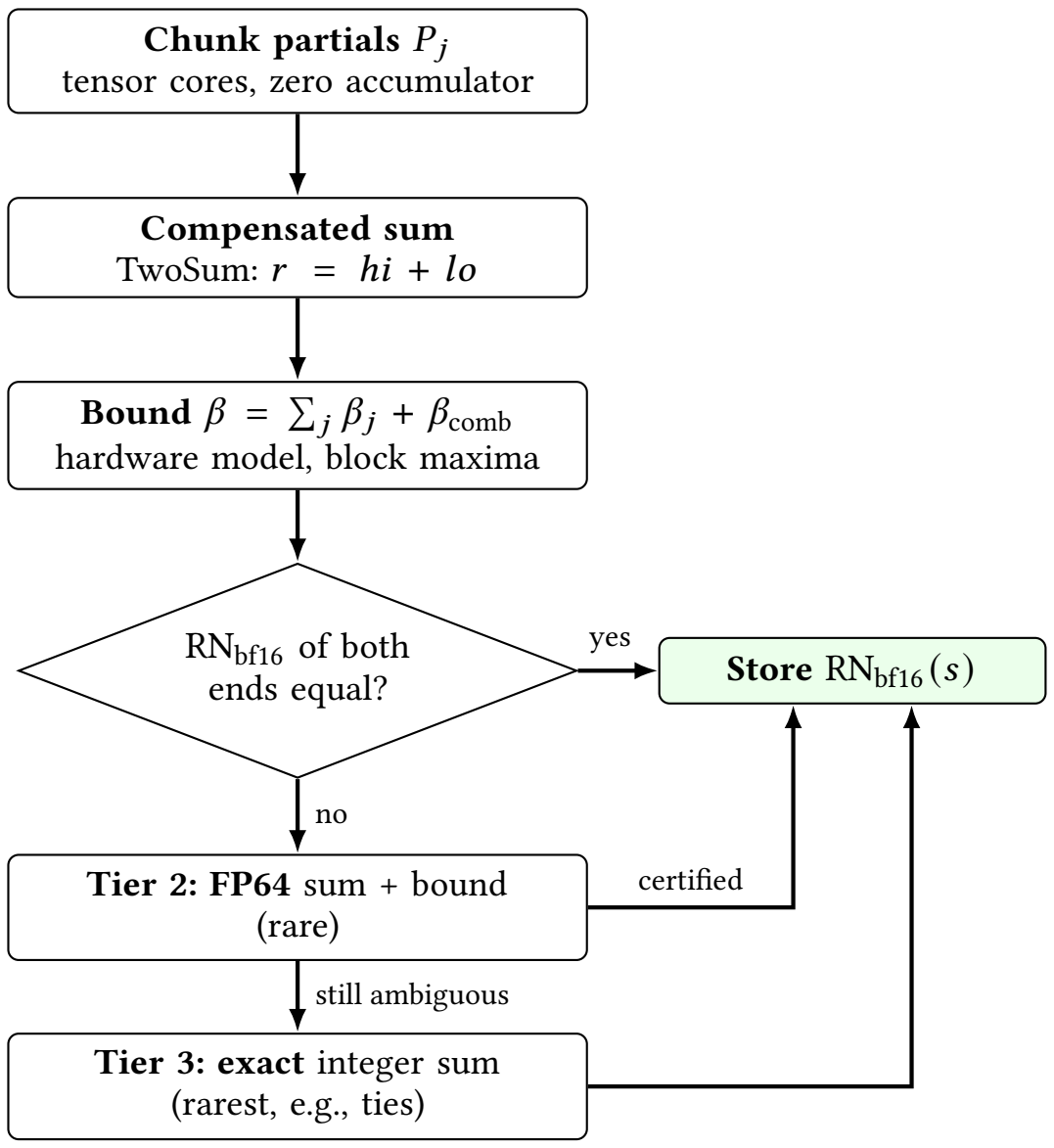
\begin{figure}[t]
  \centering
  \begin{tikzpicture}[
  font=\footnotesize,
  box/.style={draw, rounded corners=2pt, align=center, inner sep=3pt, text width=3.7cm},
  dec/.style={draw, diamond, aspect=2.6, align=center, inner sep=1pt, text width=2.2cm},
  arr/.style={-{Latex[length=1.6mm]}, thick},
]
\node[box] (chunks) at (0,0) {\textbf{Chunk partials} $P_j$\\tensor cores, zero accumulator};
\node[box] (comb) at (0,-1.26) {\textbf{Compensated sum}\\TwoSum: $r = hi + lo$};
\node[box] (bound) at (0,-2.53) {\textbf{Bound} $\beta = \sum_j \beta_j + \beta_{\mathrm{comb}}$\\hardware model, block maxima};
\node[dec] (d1) at (0,-4.12) {$\RNbf$ of both ends equal?};
\node[box, fill=green!8, text width=2.4cm] (store) at (3.75,-4.12) {\textbf{Store} $\RNbf(s)$};
\node[box] (fp64) at (0,-5.72) {\textbf{Tier 2: FP64} sum + bound\\(rare)};
\node[box] (exact) at (0,-6.93) {\textbf{Tier 3: exact} integer sum\\(rarest, e.g., ties)};
\draw[arr] (chunks) -- (comb);
\draw[arr] (comb) -- (bound);
\draw[arr] (bound) -- (d1);
\draw[arr] (d1) -- node[above, pos=0.4, font=\scriptsize] {yes} (store);
\draw[arr] (d1) -- node[right, font=\scriptsize] {no} (fp64);
\draw[arr] (fp64) -- node[right, font=\scriptsize] {still ambiguous} (exact);
\draw[arr] (fp64.east) -| node[pos=0.25, above, font=\scriptsize] {certified} ([xshift=-4mm]store.south);
\draw[arr] (exact.east) -| ([xshift=4mm]store.south);
\end{tikzpicture}
  \Description{A vertical flow. Chunk partial sums from tensor cores feed a compensated TwoSum combination, then an error bound from a hardware model, then a decision whether both ends of the interval round to the same BF16 value. Yes leads to storing that value. No leads to an FP64 recomputation with its own check, and if still ambiguous, to an exact integer sum.}
  \caption{Certified rounding for one output of a matrix multiplication. The fast path keeps tensor-core arithmetic, and only outputs whose rounding the bound cannot certify move to the FP64 and exact tiers. Chunks can be formed and combined in any order. The bound holds for every order.}
  \label{fig:pipeline}
\end{figure}

We now show how to meet the specification for a matrix multiplication while keeping today's tensor-core arithmetic for almost every output. Consider one output $s = \sum_{i=1}^{K} p_i$ with exact products $p_i = x_i w_i$ of BF16 values. An implementation computes a value $r$ and a bound $\beta$ with $|r - s| \le \beta$, \emph{certifies} the rounding when the whole interval rounds to one BF16 value, and otherwise recomputes. \Cref{fig:pipeline} summarizes the steps.

\subsection{Certificates}
\label{sec:certificate}

\begin{proposition}[Certified outputs agree]
\label[proposition]{prop:agreement}
Let $s \in \R$, and let $[\ell_A, h_A]$ and $[\ell_B, h_B]$ be intervals that both contain $s$. If $\RN_{\Fmt}(\ell_A) = \RN_{\Fmt}(h_A)$ and $\RN_{\Fmt}(\ell_B) = \RN_{\Fmt}(h_B)$, then $\RN_{\Fmt}(\ell_A) = \RN_{\Fmt}(\ell_B) = \RN_{\Fmt}(s)$.
\end{proposition}

\begin{proof}
$\RN_{\Fmt}$ is monotonically nondecreasing. Since $\ell_A \le s \le h_A$, we have $\RN_{\Fmt}(\ell_A) \le \RN_{\Fmt}(s) \le \RN_{\Fmt}(h_A) = \RN_{\Fmt}(\ell_A)$. The same argument applies to B.
\end{proof}

The check is sound at ties and across changes of binade, and it needs no coordination: one implementation may certify an output that another recomputes, and both still store $\RN_{\Fmt}(s)$. The interval endpoints are computed with outward rounding, $\ell = \RD(r - \beta)$ and $h = \RU(r + \beta)$, where $\RD$ and $\RU$ round toward $-\infty$ and $+\infty$, so the computed interval is never narrower than the true one. All bounds are evaluated in FP64 with small safety factors (\cref{app:proofs}).

\subsection{Why Worst-Case Bounds on Today's Kernels Fail}
\label{sec:naive}

The classical bound for summation holds for every order and grouping of the additions.

\begin{lemma}[Order-independent bound~\cite{higham2002accuracy}]
\label[lemma]{lem:tree}
If $\shat$ is computed from $p_1, \ldots, p_n$ by any $n-1$ floating-point additions, each satisfying $\mathrm{fl}(a + b) = (a + b)(1 + \delta)$ with $|\delta| \le u$, then
\begin{equation}
  |\shat - s| \le \gamma_{n-1}(u) \sum_{i=1}^{n} |p_i|, \qquad \gamma_k(u) = \frac{k u}{1 - k u}.
  \label{eq:tree}
\end{equation}
With truncation instead of rounding, the same holds with $u$ replaced by $2u$.
\end{lemma}

Applied to today's tensor-core accumulation, \cref{eq:tree} is not even valid as stated: a tensor core aligns the terms of each step to the largest one and truncates the others, so a small term can lose all its bits. A valid bound of the same form follows from each GPU's hardware model (\cref{sec:hw-model}, \cref{app:proofs}): of similar size on H100, and smaller on MI300X, whose alignment error does not grow with the running sum. Such bounds are far too loose for certification. They charge every one of the hundreds of instruction-level roundings at its worst, in the same direction, and against $\sum |p_i|$, which with cancellation is much larger than the partial sums actually computed. On real activations of Llama-3.1-8B-Instruct, the valid bounds leave 92--100\% of the outputs on H100 and 40--96\% on MI300X uncertified (\cref{tab:flags}), although the FP32 result of this accumulation rounds to the wrong BF16 value for only 0.17--0.80\% of them on H100, whose matrix units truncate, and 0.02--0.05\% on MI300X, which rounds to nearest. Synthetic activations give the same picture (\cref{app:simulation}). We therefore change the computation slightly so that a rigorous bound becomes tight.

\subsection{The FP32-First Fast Path}
\label{sec:fastpath}

We split the $K$ products into $m = K / \kc$ contiguous chunks $C_1, \ldots, C_m$ of $\kc$ products each, with $\kc$ equal to one tensor-core instruction ($\kc = 16$) or a few ($\kc = 64$). Each chunk is computed on tensor cores \emph{starting from a zero accumulator}, giving an FP32 value $P_j$ with exact chunk sum $s_j = \sum_{i \in C_j} p_i$. The chunk values are then combined on ordinary floating-point units with the error-free transformation TwoSum~\cite{ogita2005accurate}: in IEEE round-to-nearest arithmetic, $\mathrm{TwoSum}(a, b)$ returns $\sigma = \mathrm{fl}(a + b)$ and the exact rounding error $e = a + b - \sigma$. Accumulating $\sigma$ in one FP32 word and the errors in another is Ogita, Rump, and Oishi's \textsc{Sum2}~\cite{ogita2005accurate} (\cref{alg:certify}, lines~2--5).

\begin{algorithm}[t]
  \caption{Certified rounding of one output $s = \sum_{i=1}^{K} x_i w_i$ to BF16, with $O(m)$ work beyond the $K$ products in the common case}
  \label{alg:certify}
  \begin{algorithmic}[1]
    \REQUIRE BF16 vectors $x, w$; chunk size $\kc$; hardware parameters $(b, w)$
    \STATE for each chunk $j$: $P_j \gets$ tensor-core dot product of $x_{C_j}, w_{C_j}$ from a zero accumulator \hfill $\triangleright$ FP32
    \STATE $hi \gets 0$, $lo \gets 0$ \hfill $\triangleright$ FP32
    \FOR{$j = 1, \ldots, m$}
      \STATE $(hi, e) \gets \mathrm{TwoSum}(hi, P_j)$; \quad $lo \gets \mathrm{fl}(lo + e)$
    \ENDFOR
    \STATE $r \gets hi + lo$ \hfill $\triangleright$ evaluated in FP64
    \STATE $\beta \gets \sum_j \beta_j + \beta_{\mathrm{comb}}$ \hfill $\triangleright$ \cref{thm:enclosure,cor:chunk}
    \STATE $\ell \gets \RD(r - \beta)$; \quad $h \gets \RU(r + \beta)$
    \IF{$\RNbf(\ell) = \RNbf(h)$}
      \STATE \textbf{return} $\RNbf(\ell)$ \hfill $\triangleright$ certified (common case)
    \ENDIF
    \STATE repeat lines 7--11 with an FP64 sum and the FP64 form of \cref{eq:tree} \hfill $\triangleright$ rare
    \STATE \textbf{return} $\RNbf(\textsc{ExactSum}(x, w))$ \hfill $\triangleright$ rarest
  \end{algorithmic}
  {\footnotesize A result that rounds to zero is returned as $+0$ (\cref{sec:spec-def}).\par}
\end{algorithm}

\begin{theorem}[Enclosure]
\label{thm:enclosure}
Suppose $|P_j - s_j| \le \beta_j$ for every chunk, and the combination runs in IEEE round-to-nearest FP32 with unit roundoff $\uS = 2^{-24}$, without flushing subnormals to zero, and without overflow. Let $\Sigma_P = \sum_j |P_j|$ and $\gamma = \gamma_{m-1}(\uS)$. Then $|r - s| \le \sum_j \beta_j + \beta_{\mathrm{comb}}$, where
\begin{equation}
  \beta_{\mathrm{comb}} = \frac{\uS\,(|r| + \gamma^2 \Sigma_P)}{1 - \uS} + \gamma^2 \Sigma_P .
  \label{eq:comb}
\end{equation}
\end{theorem}

The proof (\cref{app:proofs}) combines the \textsc{Sum2} error bound~\cite{ogita2005accurate} with the chunk bounds. Two properties make the enclosure tight. The combination contributes only a second-order term, because its rounding errors are captured rather than accumulated. And each chunk's error is relative to that chunk's own largest product, not to a running sum that grows over the whole dot product. In the synthetic setting above, the uncertified fraction falls from 96--100\% on H100 and 41--53\% on MI300X to 2--4\% (\cref{app:simulation}).

\subsection{A Hardware Model for Chunk Errors}
\label{sec:hw-model}

The bounds $\beta_j$ must hold for the actual tensor-core arithmetic. We use the block model suggested by published measurements~\cite{badash2026hawkeye,khattak2025tensorcores,xie2025mmasim} and validate its parameters on every GPU we use (\cref{sec:eval-bounds}). For $v \neq 0$ let $\Ex(v) = \lfloor \log_2 |v| \rfloor + 1$, so that $|v| < 2^{\Ex(v)}$, and let $2^{\Ex(0)} = 0$.

\begin{assumption}[Block model $H(b, w)$]
\label[assumption]{ass:hw}
A tensor-core instruction is a chain of blocks. A block takes an incoming FP32 accumulator $a$ and at most $b$ exact products. It aligns all its terms to the largest among them, keeps $w$ bits counted from the leading bit of the largest term and truncates the remaining bits toward zero, adds the kept bits exactly, and truncates the sum to FP32. Subnormal results may be flushed to zero.
\end{assumption}

\begin{lemma}[Block error]
\label[lemma]{lem:block}
Under \cref{ass:hw}, a block with term set $T$ (including $a$ if $a \neq 0$) and a finite output $o$ satisfies
\begin{equation}
  \Bigl| o - \sum_{t \in T} t \Bigr| \le |T| \cdot 2^{e_T - w} + 2^{\Ex(o) - 24} + 2^{-126}, \qquad e_T = \max_{t \in T} \Ex(t).
  \label{eq:block}
\end{equation}
\end{lemma}

Inside a chunk, intermediate block outputs are not observable. We therefore bound each block's terms with quantities that are: the observed chunk value $P_j$ and the \emph{block maxima} $A_j = \max_{i \in C_j} |x_i|$ and $B_j = \max_{i \in C_j} |w_i|$, whose product $\Pmax_j = A_j B_j$ bounds every product in the chunk. Weight maxima are computed once when the model is loaded, and activation maxima take one pass over each input row.

\begin{corollary}[Chunk bound]
\label[corollary]{cor:chunk}
Let chunk $j$ consist of $c = \kc / b$ blocks, the last producing $P_j$, and let $\rho = 1 + 2^{-12}$ (sufficient whenever $w \ge 22$ and $\kc \le 128$, as shown in \cref{app:proofs}). Under \cref{ass:hw}, and if $b\,\Pmax_j \ge 2^{-100}$, $|P_j - s_j| \le \beta_j$ with
\begin{multline}
  \beta_j = \sum_{t=1}^{c} \Bigl[ n_t \cdot 2^{\Ex\left(\max\{(t-1)\, b\, \Pmax_j \rho,\; \Pmax_j\}\right) - w} \\ + 2^{\Ex(O_t) - 24} + 2^{-126} \Bigr],
  \label{eq:chunk}
\end{multline}
where $n_1 = b$, $n_t = b + 1$ for $t > 1$, $O_t = t\, b\, \Pmax_j \rho$ for $t < c$, and $O_c = P_j$. (If $b\,\Pmax_j < 2^{-100}$, the trivial bound $\beta_j = |P_j| + \kc \Pmax_j$ applies.)
\end{corollary}

For a single-block instruction, such as Hopper's 16-product step~\cite{badash2026hawkeye}, \cref{eq:chunk} reduces to $16 \cdot 2^{\Ex(\Pmax_j) - w} + 2^{\Ex(P_j) - 24} + 2^{-126}$.
MI300X's matrix instructions align differently: each block aligns its at most $b$ products to the largest exponent sum $e$ among the products only, not to the accumulator. It truncates the products toward zero at the quantum $q = 2^{e + 1 - w}$ and adds them exactly. It then rounds this sum and the accumulator down on grids set by the larger of $e$ and the accumulator's exponent, rounds their sum down to 32 significant bits, and rounds the result to the nearest FP32 value. This is Algorithm~10 of MMA-Sim~\cite{xie2025mmasim} with 24 fraction bits ($w = 25$), and our measurements reproduce it (\cref{app:validation}). For this \emph{products-aligned} variant of \cref{ass:hw}, charging each of these roundings to a term gives
{%
\begin{multline}
  \beta_j = \sum_{t=1}^{c} \Bigl[ n_t \cdot 2^{e(A_j) + e(B_j) + 1 - w} \\ + 2^{\Ex(O_t) - 25} + 2^{\Ex(O_t) - 32} + 2^{-126} \Bigr],
  \label{eq:chunk-pa}
\end{multline}}
with $e(v) = \max\{\Ex(v) - 1, -126\}$ and $n_t$, $O_t$, $\rho$ as in \cref{cor:chunk}, for $b = 8$, $22 \le w \le 25$, and $\kc \le 128$ (\cref{app:proofs}). Its alignment term does not grow with the running sum. Both bounds as we use them also add $\kc\, 2^{-126} (1 + A_j + B_j)$, which covers matrix units that flush subnormal inputs or products, and alignment by exponent sums when an input is subnormal (\cref{app:proofs}). \Cref{tab:hw-params} lists the parameters we use.

\begin{table}[t]
  \centering
  \caption{Hardware-model parameters per GPU and matrix instruction, measured with the tests of \cref{app:validation} and validated in \cref{sec:eval-bounds}. We use a window $w$ one bit narrower than measured, as a margin.}
  \label{tab:hw-params}
  \small
  {%
  \begin{tabularx}{\columnwidth}{@{}l>{\raggedright\arraybackslash}Xlcc@{}}
    \toprule
    GPU & Instructions & Model & $b$ & $w$ (meas.) \\
    \midrule
    H100 & \texttt{wgmma} m64n64k16, \texttt{mma.sync} m16n8k16 & \cref{ass:hw}~\cite{badash2026hawkeye,khattak2025tensorcores} & 16 & 25 (26) \\
    MI300X & \texttt{v\_mfma\_f32} 16x16x16, 32x32x8 (BF16) & \cref{eq:chunk-pa}~\cite{xie2025mmasim} & 8 & 24 (25) \\
    \bottomrule
  \end{tabularx}}
\end{table}

If a GPU's instruction cannot be characterized, setting $b = 1$ treats every product as its own block. This is the most conservative choice. It remains sound under weaker assumptions about alignment and costs some tightness. A platform whose arithmetic cannot be bounded at all can still comply with the specification through the FP64 tier alone.

\subsection{Recomputation, Split Sums, and Batching}
\label{sec:tiers}

\paragraph{Tiers.} An output that the fast path cannot certify is recomputed in FP64. Products of BF16 values are exact in FP64 and never overflow or underflow there, so \cref{lem:tree} applies with $\uD = 2^{-53}$ and $\sum |p_i|$ computed from the products themselves, and the bound is so tight that ambiguity remains only at exact ties and in rare cases of heavy cancellation. Those outputs are summed exactly with an integer long accumulator, in the spirit of Kulisch~\cite{kulisch2013computer}: every BF16 product is an integer below $2^{16}$ times $2^E$ with $E \in [-266, 240]$, so a fixed array of 18 64-bit words, each carrying 32 bits of payload, holds any sum of up to $2^{20}$ products exactly.

\paragraph{An FP64-first instance.} The certificate does not depend on how $r$ is computed. On GPUs with fast FP64 matrix units, an implementation can instead compute $r$ by an FP64 matrix multiplication of the upcast operands and bound it with the chained bound of \cref{app:proofs} for an FP64 accumulator (53 bits instead of 24), under a model of the FP64 matrix instruction ($b = 1$, $w = 50$ on both GPUs we evaluate, validated in \cref{sec:eval-bounds}), with $S$ from the Cauchy--Schwarz inequality. The worst-case bound that leaves most outputs uncertified for FP32 accumulation (\cref{sec:naive}) is tight in FP64, whose 29 additional bits push the error far below the BF16 rounding granularity: on real activations it leaves about five in a million outputs for the exact tier. Because both instances store $\RNbf(s)$, an implementation can use either one for each matrix multiplication without affecting any other component (\cref{prop:bitidentical}).

\paragraph{Split sums.} When a sum is split across $G$ GPUs (row-parallel layers) or across thread blocks (split-K), each part $g$ produces $r_g$ and $\beta_g$ as above. The parts are combined in FP64, never rounded to BF16, and rounded once at the end.

\begin{proposition}[Split sums]
\label[proposition]{prop:split}
If $|r_g - s^{(g)}| \le \beta_g$ for each part and $R$ is computed from $r_1, \ldots, r_G$ by any $G-1$ FP64 additions, then $|R - s| \le \sum_g \beta_g + \gamma_{G-1}(\uD) \sum_g |r_g|$.
\end{proposition}

\paragraph{Batching.} A tensor-core instruction computes each output element from its own row and column only, and the remaining steps of \cref{alg:certify} act on one output at a time. The certified output of a row therefore does not depend on which other rows share the batch, and after certification it does not depend on the order or tiling either.

\subsection{Cost Model}
\label{sec:cost-model}

The fast path changes the work per output in three ways. Let $F_{\mathrm{TC}}$, $F_{32}$, and $F_{64}$ be the throughputs of BF16 tensor cores (in operations per second), FP32 vector units, and FP64 vector units (in instructions per second), and $f$ the fraction of outputs that need recomputation.
\begin{itemize}
  \item \textbf{Compensation and bound bookkeeping:} about $c_{\mathrm{op}}$ vector operations per chunk (TwoSum, the error word, and the bound terms), against $2\kc$ tensor-core operations. Without overlap this adds a fraction $c_{\mathrm{op}} F_{\mathrm{TC}} / (2 \kc F_{32})$ of the tensor-core time. Larger chunks reduce it at the price of looser bounds. Our prototype issues $c_{\mathrm{op}} = 16$ (H100) and 18 (MI300X) instructions, and with the measured throughputs this term is 13--14 times the tensor-core time on both GPUs, and a model that charges each class of vector instruction at its own measured rate explains about 70\% of the measured prefill time of the fast-path kernel.
  \item \textbf{Recomputation:} each flagged output costs $2K$ FP64 operations, adding about $f\, F_{\mathrm{TC}} / F_{64}$ of the tensor-core time, and reads $4K$ bytes of operands unless they are still cached, which dominates in our prototype (\cref{sec:eval-cost}).
  \item \textbf{Re-reading weights:} in memory-bound decoding with $M$ rows, the recomputation pass re-reads the weight rows of flagged outputs, so once $M f$ approaches 1, almost every weight row is read twice.
\end{itemize}
The FP64-first instance costs about $F_{\mathrm{TC}} / F_{64}^{\mathrm{TC}}$ times the tensor-core time once a layer is compute-bound, where $F_{64}^{\mathrm{TC}}$ is the FP64 matrix throughput ($F_{\mathrm{TC}} / F_{64}^{\mathrm{TC}}$ is about 12 on H100 and 7 on MI300X, measured), and it reads FP64 operands. The model predicts that the FP32-first instance is preferable in memory-bound decoding and on GPUs whose FP64 matrix throughput is a small fraction of their BF16 throughput, that its compute-bound cost is dominated by the bookkeeping term unless the vector work overlaps with tensor-core work, and that the FP64-first instance is preferable in compute-bound regimes on GPUs with fast FP64 matrix units. \Cref{sec:eval-cost} confirms these predictions on H100 and MI300X.

\section{Certified Attention}
\label{sec:attention}

FlashAttention-style kernels~\cite{dao2022flashattention,dao2024flashattention2} process keys in tiles. They compute scores on tensor cores with FP32 accumulation, keep a running maximum $m$ of the scores, compute probabilities $2^{t - m}$ in FP32, round them to BF16 to feed the tensor cores for the product with $V$, rescale earlier partial results by $2^{m_{\mathrm{old}} - m_{\mathrm{new}}}$ whenever the maximum grows, and finally divide by the sum of the \emph{unrounded} probabilities. The rounding of the probabilities is where tiling enters: $m$ is an arbitrary real number that depends on which keys have been seen, so the values being rounded, and their errors, change with the tile size (\cref{tab:attn-example}). Our design keeps this structure and removes the dependence.

\subsection{Specification}
\label{sec:attn-spec}

\begin{definition}[BF16-probability attention]
\label[definition]{def:attn-spec}
For head dimension $d$, let $\hat c$ be the fixed FP32 constant $\RNfp(\log_2(e) / \sqrt{d})$. For one query $q$ and the keys $j \in J$ admitted by the mask, with BF16 vectors $k_j$ (after rotary embedding) and $v_j$, let $t_j = \hat c \, (q \cdot k_j)$, exactly, and
\begin{equation}
  \hat p_j = \RN^{*}_{\mathrm{bf16}}\bigl(2^{t_j}\bigr), \qquad N = \sum_{j \in J} \hat p_j\, v_j, \qquad D = \sum_{j \in J} \hat p_j ,
  \label{eq:attn}
\end{equation}
where $\RN^{*}_{\mathrm{bf16}}$ rounds the significand to BF16's 8 bits without limiting the exponent, and $N$ and $D$ are exact. The attention output is $\RNbf(N / D)$, componentwise.
\end{definition}

The probabilities are BF16 values, as in FlashAttention, so accuracy is in the same class as today's kernels. Unlike FlashAttention, numerator and denominator use the same rounded probabilities, so the output is a true weighted average of the values. Because the probabilities and values are BF16, every product $\hat p_j v_j$ is exact, and $N$ and $D$ are sums of exact products, like the output of a matrix multiplication. Specifying the scale $\hat c$ as an FP32 constant, as kernels already store it, makes every $t_j$ a dyadic rational, which keeps all exceptional cases decidable with integer arithmetic.

\subsection{Scale Invariance and Exact Rescaling}
\label{sec:attn-scale}

\begin{lemma}[Scale invariance]
\label[lemma]{lem:scale}
For every integer $M$ and real $x > 0$ such that $2^{-M} x$ lies in BF16's normal range, $\RNbf(2^{-M} x) = 2^{-M}\, \RN^{*}_{\mathrm{bf16}}(x)$.
\end{lemma}

A kernel that keeps its running maximum $M$ as an \emph{integer}, rounding the largest score seen so far up, and computes $\RNbf(2^{t_j - M})$ therefore obtains $2^{-M} \hat p_j$ exactly, whatever tiles it has seen. When $M$ grows by $\Delta$, the partial numerator and denominator are rescaled by $2^{-\Delta}$, which is exact barring underflow, and partial results from different key-value splits or GPUs merge the same way. Probabilities below BF16's normal range relative to the maximum, smaller than $2^{-126}$, may be flushed. Their total contribution is covered by an absolute term in the bounds, and the exact fallback uses \cref{eq:attn} directly. Hardware softmax designs also use an integer maximum, there to make normalization cheap~\cite{stevens2021softermax,ulhaq2026shift} (\cref{sec:related}).

\subsection{Certifying the Probabilities}
\label{sec:attn-p}

The fast path keeps today's structure: scores from tensor cores with FP32 accumulation, in compensated per-instruction chunks as for linear layers, scaling by $\hat c$ and subtracting $M$ in FP32, and the hardware's FP32 base-2 exponential. Let $\eta_j$ bound the error of the computed exponent $\hat t_j - M$. It combines the accumulation bound for the score (\cref{thm:enclosure} with the chunk bounds of \cref{sec:hw-model}) with the roundings of the scaling and subtraction. Let $\varepsilon_e$ bound the relative error of the exponential, which for an FP32 function of one input can be established by exhaustive testing~\cite{cankaya2026bitexact}. Over all inputs in $[-126, 0]$ we measured about $1.5 \times 10^{-7}$ on H100 and $8.5 \times 10^{-8}$ on MI300X (2.5 and 1.4 times $2^{-24}$). Then $2^{t_j - M}$ lies in $[\hat P_j\, 2^{-\eta_j} / (1 + \varepsilon_e),\; \hat P_j\, 2^{\eta_j} / (1 - \varepsilon_e)]$, where $\hat P_j$ is the computed FP32 probability, and the probability is certified when both ends round to the same BF16 value.

FP32 carries 16 more bits than BF16, so uncertain probabilities are rare: on real activations, 0.41\% on H100 and 0.72\% on MI300X with compensated scores (\cref{sec:eval-attn}). Compensation is needed: for a single FP32 accumulation over all 128 products, the certified bound grows with the largest product rather than with the score, and it leaves 79\% (H100) and 13\% (MI300X) of probabilities uncertain.
An uncertain probability is resolved inside the kernel: its score is recomputed exactly from the 128 products, and $2^{t_j - M}$ is evaluated with rising precision until its rounding is certain. This always terminates:

\begin{lemma}[No probability is a rounding boundary]
\label[lemma]{lem:noboundary}
If $t$ is a dyadic rational, then $2^{t}$ is never the midpoint between two adjacent BF16 values, at any exponent.
\end{lemma}

\subsection{Certifying the Output}
\label{sec:attn-out}

The machinery of \cref{sec:certify} applies to $N$ and $D$ unchanged. The product with $V$ runs on the same BF16 tensor cores as today, accumulated in per-instruction chunks from zero and combined with TwoSum, and the denominator is computed the same way through an extra column of ones in $V$. \Cref{thm:enclosure,cor:chunk} give intervals $[N_\ell, N_h]$ and $[D_\ell, D_h]$ with $D_\ell > 0$, and the output component lies in their quotient interval.

\begin{proposition}[Attention enclosure]
\label[proposition]{prop:attn}
If $N \in [N_\ell, N_h]$ and $D \in [D_\ell, D_h]$ with $D_\ell > 0$, then $N/D$ lies between the smallest and the largest of the four quotients $N_\ell/D_\ell$, $N_\ell/D_h$, $N_h/D_\ell$, and $N_h/D_h$.
\end{proposition}

Outputs whose rounding the interval cannot certify are first recomputed in FP64 from the certified probabilities: every product $\hat p_j v_j$ is exact in FP64, so \cref{lem:tree} with $u = 2^{-53}$, plus a term for underflow, bounds $N$ and $D$ tightly. Outputs that remain uncertain are resolved exactly: $N$ and $D$ are exact dyadic rationals, computed with an integer long accumulator from the certified probabilities, and $\RNbf(N/D)$, including ties, is decided with integer arithmetic. The fallback needs the row's probabilities again. During decoding, a kernel can write them as a side output, about 1.6\% extra memory traffic next to reading the key-value cache for Llama-3.1-8B at 4{,}096 keys. During prefill, flagged rows recompute their scores.

Output components are harder to certify than probabilities, because attention outputs are weighted averages with cancellation: many components are close to zero, where BF16 values are closely spaced. On real activations, compensated accumulation leaves 2.7\% (H100) and 4.8\% (MI300X) of output components uncertified, and 76\% and 87\% of query rows contain at least one (\cref{sec:eval-attn}). After the FP64 recomputation, about one component in a million remains uncertain (\cref{sec:eval-attn}).
Since most query rows need this recomputation for some component, its cost matters for a fast kernel, especially in prefill. Its arithmetic is small, 1.3\% (H100) and 2.2\% (MI300X) of the fast path's products plus about 0.3 points for the denominators (\cref{sec:eval-attn}), but its running time can only be measured in such a kernel, which is future work (\cref{sec:discussion}).

\subsection{What Changes in a FlashAttention Kernel}
\label{sec:attn-changes}

The tile loop, memory layout, BF16 key-value cache, and the two tensor-core products stay as they are. The changes are: keep the running maximum as an integer, so that rescaling is exact; accumulate the scores in compensated per-instruction chunks; check each probability's BF16 rounding and resolve the rare uncertain ones; sum the \emph{rounded} probabilities for the denominator; accumulate the product with $V$ in compensated per-instruction chunks; merge key-value splits by exact rescaling; and certify each output, with the FP64 and exact fallbacks above. During decoding, attention is memory-bound, so the extra arithmetic can be largely hidden behind reading the key-value cache. During prefill, it adds bookkeeping and the recomputation of flagged rows.
We implemented this design at reference speed, with key tiles of 16, 64, and 128 keys and one or four key-value splits. On real activations of Llama-3.1-8B-Instruct it gives the same bits on H100 and MI300X in every configuration and matches an exact computation on every output we checked.

\section{Implementation}
\label{sec:impl}

We implemented certified rounding in Certunda at reference speed, plus one fused prototype for measuring cost. All components run unchanged on NVIDIA (CUDA) and AMD (ROCm) GPUs.

\paragraph{Chunk partials.} A Triton~\cite{tillet2019triton} kernel computes, for every output and chunk, the FP32 tensor-core dot product of a $\kc$-wide slice of $K$ from a zero accumulator, together with the block maxima. We record the matrix instruction that each compiled kernel uses, because the hardware model's parameters depend on it.
With Triton 3.5.1 and PyTorch 2.9.1 (CUDA 12.6 on H100, ROCm 6.4 on MI300X), our kernels compile to the instructions of \cref{tab:hw-params}. Every certified kernel is checked after compilation and rejected if it uses any other matrix instruction.

\paragraph{Combination, bounds, and certificate.} \textsc{Sum2}, the bounds of \cref{thm:enclosure,cor:chunk}, outward rounding of the interval, and the BF16 certificate run as vectorized GPU code. We round FP64 values to BF16 with a dedicated round-to-nearest-even routine on the bit pattern, never by casting through FP32, which can round twice.

\paragraph{An independent implementation.} To test agreement without shared kernels, we wrote the FP64-first instance (\cref{sec:tiers}) as a second implementation that shares no arithmetic code with the first (the version used for the agreement tests, while the faster version timed in \cref{sec:eval-cost} reuses the certificate's rounding code): it relies on the vendor's FP64 matrix multiplication and falls back to exact summation with Python integers. A third, slow reference computes every output exactly on the CPU.

\paragraph{Fused prototype.} For cost measurements, a single Triton kernel performs the whole fast path in registers: it zeroes a chunk accumulator before each tensor-core step, folds the result into compensated $(hi, lo)$ tiles, accumulates the bound terms from the block maxima, and writes BF16 outputs with a bitmap of flagged outputs. A matched kernel with the same tiling accumulates normally and rounds to BF16.
Tiles are $64 \times 64$ with Hopper's \texttt{wgmma} m64n64k16 and MI300X's $16 \times 16 \times 16$ MFMA instruction, the instructions validated in \cref{sec:eval-bounds}, and $16 \times 16$, $16 \times 32$, or $16 \times 64$ for decoding, where the inner dimension can also be split into parts combined by \cref{prop:split}. Each chunk is a separate \texttt{tl.dot} without accumulator argument, and we check in the compiled code that every such dot starts from a zero constant, and we disable floating-point contraction. The bound terms are powers of two read from FP32 exponent fields and summed in FP32 with factors that cover every rounding upward, so the evaluated bound is never below that of \cref{cor:chunk}. Flagged outputs are compacted on the GPU and recomputed by a second kernel with FP64 vector arithmetic. For the FP64-first instance, one fused kernel evaluates the certificate after the vendor's FP64 matrix multiplication.

\paragraph{Hardware-model validation.} Tests in the style of Hawkeye~\cite{badash2026hawkeye} measure each instruction's accumulation and check the bound against exact chunk sums (\cref{app:validation,sec:eval-bounds}).

\paragraph{Elementwise operations.} Operations that the specification defines as IEEE operations are executed as separate, explicitly rounded operations: the reference implementation uses unfused PyTorch operations, and kernels are compiled without contraction into fused multiply-adds, without flush-to-zero, and without TF32. RMSNorm's mean of squares uses an exact integer sum, its reciprocal square root the exact test of \cref{lem:rsqrt}, rotary embeddings precomputed tables of correctly rounded cosines and sines for positions below 8{,}192, and SiLU uses a table of all $2^{16}$ correctly rounded values.
On both GPUs, for 1 to 4{,}096 tokens, the rotary embeddings take 1.0--1.8$\times$ as long as Hugging Face's rotation compiled with \texttt{torch.compile}, which in addition computes the cosines and sines in every forward pass. RMSNorm with its exact sum and SiLU as a table lookup take 2.3--6.0$\times$ and 2.6--9.4$\times$ as long as compiled kernels, about 8--10 microseconds more per call when decoding. Both are reference implementations: the lookup runs as separate PyTorch operations, and an FP64 sum certified against its error bound, with the exact sum as a fallback, would give RMSNorm the same results with less work.

\paragraph{Attention measurement.} To evaluate the attention design before building its kernel, we capture post-rotary queries, keys, and values from real prompts and compute, offline, which probabilities and outputs the fast path would certify (\cref{sec:eval-attn}).

\paragraph{Whole model, log-probabilities, and sampling.} A reference implementation composes these operations into Llama-3.1-8B-Instruct in Hugging Face's order, from token IDs to BF16 logits, with a key-value cache for token-by-token decoding and an optional tensor-parallel degree of 2 in Megatron's layout~\cite{shoeybi2019megatron}. Log-probabilities are computed on the GPU in FP64 interval arithmetic built only from IEEE operations with outward rounding. When both ends of the interval round to the same normal FP32 value, that value is the correctly rounded one. The rest go to an exact CPU reference at rising precision, which always terminates (\cref{lem:logprob}). The sampler draws one 64-bit word per token from Philox4x64-10, keyed by the seed and counted by sequence and position, and returns the first token in vocabulary order whose cumulative probability exceeds the word divided by $2^{64}$. An FP64 computation with a certificate decides almost every draw, and exact arithmetic decides the rest. Greedy decoding returns the lowest index among the largest logits.

\paragraph{Exchanging results across vendors.} Our H100 and MI300X machines are separate. Each run writes SHA-256 hashes of every output tensor, keyed by layer, prompt, position, and configuration, and we compare these manifests offline.

\section{Evaluation}
\label{sec:eval}

We follow the forward pass and ask five questions. \textbf{RQ1:} On real activations, how often do today's linear layers round incorrectly, and how often must certified rounding recompute? \textbf{RQ2:} How often must certified attention recompute its probabilities and outputs? \textbf{RQ3:} Do the error bounds hold on real hardware? \textbf{RQ4:} Do independent implementations agree bit for bit across GPUs, vendors, batch compositions, and split sums? \textbf{RQ5:} What does certified rounding cost? \Cref{sec:eval-stretch} then runs the whole model, including RL rollouts generated on one vendor's GPUs and rescored on the other's.

\subsection{Setup}
\label{sec:eval-setup}

We use one NVIDIA H100 (80\,GB, driver 580.173.02) and one AMD MI300X (driver 6.16.13), each in its own machine, with PyTorch 2.9.1 built for CUDA 12.6 and ROCm 6.4, Triton 3.5.1, and Hugging Face Transformers 4.57.5, and the production stacks we compare with use vLLM 0.34.0. For real tensor parallelism of degree 2, we used two GPUs of each type for four hours. The model is Llama-3.1-8B-Instruct at a fixed revision, and Llama-3.1-70B-Instruct for log-probabilities. Inputs are activations captured with Transformers on the model's own responses to 100 GSM8K questions~\cite{cobbe2021gsm8k}, 100 OpenAssistant conversations~\cite{kopf2023openassistant}, and 100 MATH-500 problems~\cite{hendrycks2021math,lightman2023verify}: the inputs of every linear layer at 64 positions of each of these 300 sequences, the post-rotary queries, keys, and values of 50 reasoning traces of up to 4,096 tokens, and every rounding point of 20 prompts in four layers. Certified linear layers use chunks of $\kc = 16$ products, and we also report $\kc = 64$.

Vendor GEMMs run with PyTorch's default settings. Turning off reduced-precision BF16 reductions did not change the number of incorrectly rounded production outputs in any token row we measured.

\subsection{RQ1: How Often Is Recomputation Needed?}
\label{sec:eval-flags}

\begin{table}[t]
  \centering
  \caption{Real-activation results per layer type of Llama-3.1-8B-Instruct (2{,}048 token rows sampled from 300 prompts, all 32 layers, every output: $3.08 \times 10^{9}$ outputs per GPU), in percent: production outputs that differ from the correctly rounded value at batch sizes 1, 16, and 128, and outputs left uncertified (flagged) by the valid worst-case bound on today's accumulation and by the FP32-first fast path with $\kc = 16$ and $64$, the fast path under the GPU's model (\cref{tab:hw-params}) and the worst-case bound under the same model (\cref{app:proofs}).}
  \label{tab:flags}
  \footnotesize
  \begin{tabular}{@{}llcccc@{}}
  \toprule
  Layer & GPU & Prod.\ $\neq$ CR (1/16/128) & Worst-case & $\kc{=}16$ & $\kc{=}64$ \\
  \midrule
  q/k/v proj. & H100 & 0.09/0.09/0.16 & 92.1 & 2.0 & 44.1 \\
   & MI300X & 0.01/0.01/0.02 & 39.9 & 3.5 & 13.7 \\
  \addlinespace
  o proj. & H100 & 0.12/0.12/0.22 & 99.3 & 2.5 & 49.0 \\
   & MI300X & 0.03/0.03/0.03 & 53.7 & 4.4 & 15.2 \\
  \addlinespace
  gate/up proj. & H100 & 0.20/0.20/0.20 & 98.7 & 2.1 & 39.7 \\
   & MI300X & 0.02/0.02/0.02 & 49.0 & 3.6 & 11.7 \\
  \addlinespace
  down proj. & H100 & 0.44/0.44/0.30 & 100.0 & 4.6 & 75.2 \\
   & MI300X & 0.04/0.04/0.03 & 95.5 & 7.8 & 27.9 \\
  \addlinespace
  LM head & H100 & 0.24/0.24/0.24 & 99.6 & 2.3 & 45.5 \\
   & MI300X & 0.03/0.03/0.03 & 54.3 & 4.0 & 13.9 \\
  \bottomrule
\end{tabular}

\end{table}

\Cref{tab:flags} covers every output of every linear layer in all 32 layers for 2,048 token rows sampled from the 300 sequences, $3.08\times10^{9}$ outputs per GPU. Each output's correctly rounded value comes from an FP64 sum of its exact products with a rigorous bound, or from the exact oracle where that does not decide. The two GPUs computed them independently and obtained identical values. Production BF16 kernels round 0.09--0.44\% of the outputs incorrectly on H100 and 0.01--0.04\% on MI300X, whose matrix units round to nearest instead of truncating, and on H100, changing the batch from 1 to 128 alone changes 0.08--0.42\% of the outputs of five of the eight layer types. The worst-case bound on today's accumulation leaves 92--100\% of the outputs uncertified on H100 and 40--96\% on MI300X, while the FP32-first fast path with $\kc = 16$ leaves 2.0--4.6\% on H100 and 3.5--7.8\% on MI300X. With $\kc = 64$, the bound grows with every block of the chunk and 12--75\% are left, so we use $\kc = 16$. After the FP64 tier, only 390 of the 3.08 billion outputs are left on each GPU, about one in eight million. They lie on a rounding boundary or within the FP64 bound of one, and the exact tier decides them. The flags follow cancellation rather than outlier channels: the rate barely changes with a row's largest activation and is spread evenly over output channels (the 1\% most-flagged channels hold at most 3.5\% of the flags). The down projection has the highest rate, and up to 22\% of the key and value outputs of the first token, the attention sink, are flagged, but such rows are about 0.1\% of all tokens.

\subsection{RQ2: How Often Must Attention Recompute?}
\label{sec:eval-attn}

\Cref{tab:attn-real} reports the fast path on the post-rotary queries, keys, and values of the 50 reasoning traces, in layers 0, 4, \ldots, 28 with all 32 heads: 16 prefill-like rows per trace, each against all earlier keys, and the last position as a decode-like row, $2.0\times10^{5}$ and $1.3\times10^{4}$ rows per GPU. With today's scores, one FP32 accumulation per score, 79\% (H100) and 13\% (MI300X) of all the probabilities cannot be certified: H100's model charges each block an alignment error relative to the running sum, which a few large query and key components inflate. Compensated scores lower this to 0.41\% and 0.72\%, and the rate barely depends on how peaked a head is (the median row attends to about seven keys effectively). Compensated output sums leave 2.7\% and 4.8\% of the output components uncertified, a median of 1.7\% and 3.1\% per head but up to 12\% and 21\% in the most peaked heads, so most query rows need some recomputation. On MI300X, which rounds each block to nearest and aligns only its products, a single FP32 accumulation over all keys does about as well (a median of 2.6\%; \cref{tab:attn-real}); on H100 it leaves 10\%. The FP64 tier certifies all but 28 of the $2.6\times10^{7}$ components, the same 28 on both GPUs, and every component of the decode-like rows. Recomputing the flagged components in FP64 costs 1.3\% (H100) and 2.2\% (MI300X) of the fast path's products, plus about 0.3 points for the denominators, and flagged probabilities need 3 to 10 exact evaluations per row on average.

\begin{table}[t]
  \centering
  \caption{Certification of attention on real activations (Llama-3.1-8B-Instruct, 50 reasoning traces, layers 0, 4, \ldots, 28, all 32 heads, prefill-like rows, median over the 256 heads, with range, in percent). Today's sums: one FP32 accumulation per score and per output. Compensated: chunks of 16 products (\cref{sec:fastpath}). + FP64 tier: compensated, then the FP64 recomputation of \cref{sec:attn-out}. Rows with any: query rows (one head) with at least one uncertified output component.}
  \label{tab:attn-real}
  \footnotesize
  \begin{tabular}{@{}lccc@{}}
  \toprule
  Uncertified (\%) & Today's sums & Compensated & + FP64 tier \\
  \midrule
  \multicolumn{4}{@{}l}{\textit{H100}} \\
  \quad Probabilities & 88 (15--100) & 0.43 (0.12--0.72) & -- \\
  \quad Output components & 10 (3--18) & 1.7 (0.35--12) & 0 (0--<0.01) \\
  \quad Rows with any & 98 (80--100) & 77 (36--100) & 0 (0--0.25) \\
  \midrule
  \multicolumn{4}{@{}l}{\textit{MI300X}} \\
  \quad Probabilities & 14 (2--23) & 0.74 (0.2--1.2) & -- \\
  \quad Output components & 2.6 (0.69--10) & 3.1 (0.67--21) & 0 (0--<0.01) \\
  \quad Rows with any & 90 (53--100) & 90 (57--100) & 0 (0--0.25) \\
  \bottomrule
\end{tabular}

\end{table}

\subsection{RQ3: Do the Bounds Hold?}
\label{sec:eval-bounds}

We validated the bounds in three ways. First, targeted probes measured how each matrix instruction accumulates (\cref{tab:hw-params}), and a software model built from these measurements reproduces the GPUs' chunk results bit for bit on $7.2\times10^{5}$ (H100) and $1.08\times10^{6}$ (MI300X) sampled chunks. Second, we checked the bounds on $3.0\times10^{9}$ GEMM-shaped chunks of nine input kinds, including adversarial patterns built for the measured window, for both chunk sizes and every instruction configuration, and on $1.8\times10^{9}$ more for MI300X's products-aligned bound. No chunk violated its bound, and the largest error was 0.50 of the bound on H100 and 0.34 on MI300X, both with $\kc = 16$. The chained bound of today's accumulation on MI300X (\cref{app:proofs}) held on $9.4\times10^{6}$ outputs of the same input kinds with $K$ from 128 to 14{,}336; on chains built so that every block rounds the same way, the error reached 99\% of it. Third, each of the $3.08\times10^{9}$ real outputs per GPU of \cref{sec:eval-flags} stayed within its bound, using at most 14\% (H100) and 9.1\% (MI300X) of it, and so did every score and output component of \cref{sec:eval-attn}. H100's measured window, 26 bits counted from the leading bit, matches the 25-bit window that Hawkeye reports, which counts the bits after it~\cite{badash2026hawkeye}. The FP64-first instance relies on each GPU's FP64 matrix multiplication staying within a chained bound. On $4.2\times10^{6}$ outputs per GPU, it used at most 6\% of it.

\subsection{RQ4: Do Independent Implementations Agree?}
\label{sec:eval-agree}

\begin{table}[t]
  \centering
  \caption{Agreement of linear-layer outputs (Llama-3.1-8B-Instruct, 128 token rows, every output of the seven projections in all 32 layers and of the LM head: $1.93\times10^{8}$ outputs per configuration and GPU). Certified implementations agree on every output, but production kernels do not. Split sums are simulated on one GPU. For production, the BF16 partial outputs are added in BF16, as an all-reduce does. Real tensor parallelism: two GPUs of each vendor, compared with one GPU, the simulated partitions, and the other vendor.}
  \label{tab:agree}
  \footnotesize
  \begin{tabular}{@{}lcc@{}}
  \toprule
  Comparison & Output comparisons & Differing \\
  \midrule
  \multicolumn{3}{@{}l}{\textit{Certified}} \\
  \quad H100 vs.\ MI300X & $5.20\times10^{9}$ & 0 \\
  \quad Batch compositions (1, 16, 128) & $6.93\times10^{9}$ & 0 \\
  \quad Split sums (1--8) & $6.93\times10^{9}$ & 0 \\
  \quad Chunk size ($\kc=16$ vs.\ $64$) & $4.62\times10^{9}$ & 0 \\
  \quad Real tensor parallelism (2 GPUs) & $1.35\times10^{9}$ & 0 \\
  \quad FP32-first vs.\ FP64-first & $1.16\times10^{9}$ & 0 \\
  \quad Exact CPU reference (sample) & $1.20\times10^{7}$ & 0 \\
  \midrule
  \multicolumn{3}{@{}l}{\textit{Production BF16}} \\
  \quad H100 vs.\ MI300X & $5.78\times10^{8}$ & $1.23\times10^{6}$ (0.21\%) \\
  \quad Batch compositions (1, 16, 128) & $3.08\times10^{9}$ & $5.01\times10^{5}$ (0.016\%) \\
  \quad Split sums (1--8) & $3.47\times10^{9}$ & $1.61\times10^{9}$ (46.5\%) \\
  \bottomrule
\end{tabular}

\end{table}

\begin{figure*}[t]
  \centering
  \includegraphics[width=0.75\textwidth]{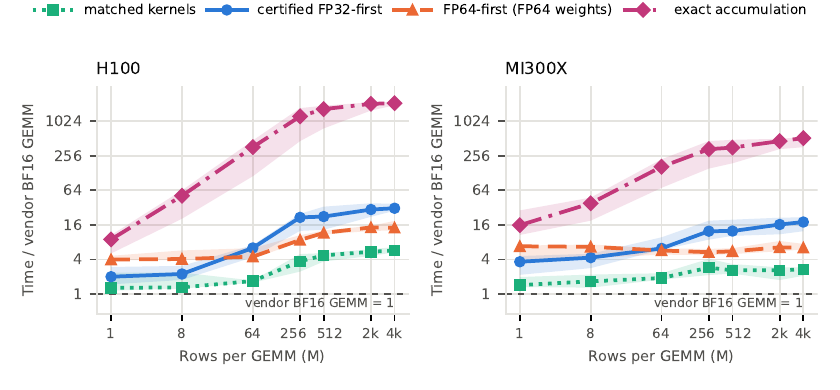}
  \Description{Two log-log panels, H100 and MI300X, with rows per matrix multiplication from 1 to 4096 on the horizontal axis and time relative to the vendor BF16 GEMM on the vertical axis. The matched kernels stay between 1.3 and 6 times. The certified FP32-first instance starts at about 2 (H100) and 4 (MI300X) times and rises to about 31 and 18 times. The FP64-first instance stays near 4 to 14 (H100) and 5 to 7 (MI300X) times and crosses below the FP32-first instance at 64 rows. Exact accumulation rises from about 9 (H100) and 16 (MI300X) times at one row to about 2,100 and 520 times at 4096 rows.}
  \caption{Cost of certified matrix multiplications, of exact accumulation, and of matched kernels versus rows per GEMM (median over layer shapes, range shaded), relative to the vendor BF16 GEMM. The certified FP32-first kernel uses $\kc = 16$. Matched kernels: our Triton kernels with the same tiles as the certified FP32-first kernel, accumulating in FP32 without the certificate. For exact accumulation, the LM head is timed up to 512 rows.}
  \label{fig:cost}
\end{figure*}

We compute every output of every linear layer for 128 token rows on both GPUs under 27 certified configurations: the FP32-first instance with $\kc \in \{16, 64\}$, split sums of 1, 2, 4, and 8 parts, and batch compositions of 1, 16, and 128 rows, and the FP64-first instance with the three batch compositions. All $2.5\times10^{10}$ comparisons agree, and a sample of $6\times10^{6}$ outputs per GPU equals the exact CPU reference (\cref{tab:agree}). Production BF16 kernels differ in 0.21\% of outputs between the GPUs, in 0.016\% between batch compositions, and in 35--57\% when partial outputs are added in BF16. Uncertified FP64 rounded once to BF16 showed no misrounding on these real outputs (on both GPUs, with every batch composition and split sum), which bounds its misrounding rate only below $1.6\times10^{-8}$ per output (95\% confidence, counting each of the $1.9\times10^{8}$ outputs once). On constructed ties and cancellations it misrounds and differs between the GPUs, batch compositions, and split sums, which the certificate detects (\cref{sec:discussion}).

\paragraph{Log-probabilities.} On real data, plain FP64 fails at the end of the forward pass. The log-probability of the next token is what RL compares between the rollout engine and the trainer. On 24,262 positions of the 8B model and 1,595 of the 70B model, FP64 computed with \texttt{log\_softmax} and rounded once to FP32 gives the wrong result at 1.0--1.1\% (8B) and 2.6\% (70B) of the positions, and with \texttt{logsumexp} at 1.5--1.7\% and 4.3\%. Most of these are confident tokens, whose log-probability is close to zero. H100 and MI300X also disagree on 0.5\% of the positions with \texttt{log\_softmax} and 0.06\% with \texttt{logsumexp}. Only a formulation that avoids the cancellation matched the correctly rounded value everywhere.

\paragraph{Real tensor parallelism.} On two H100 and on two MI300X, in Megatron's layout (row-parallel o and down projections, column-parallel q, k, v, gate, up, and LM head) and with every transfer a byte copy checked against the sender's hash, every output equals the single-GPU output and the simulated partitions, including its certification tier, and the two vendors' tensor-parallel outputs equal each other: $1.35\times10^{9}$ comparisons in all (\cref{tab:agree}).

\subsection{RQ5: What Does It Cost?}
\label{sec:eval-cost}

\begin{table}[t]
  \centering
  \caption{Cost of certifying the linear layers of Llama-3.1-8B-Instruct, weighted by workloads (attention excluded), relative to the vendor BF16 GEMMs. Sequences are the model's own generations, and GEMM times are interpolated between the measured $M$. Non-dec.: the share of time outside decoding steps (prefill, trainer forward and backward) with the vendor GEMMs. Cert.: the FP32-first instance. Best: the faster instance per matrix multiplication, with the weights also kept in FP64. Converting them per call instead raises these entries by up to 36\%. An RL step adds the trainer's backward pass at vendor speed.}
  \label{tab:cost-workloads}
  \footnotesize
  \begin{tabular}{@{}lcccccc@{}}
  \toprule
  & \multicolumn{3}{c}{H100} & \multicolumn{3}{c}{MI300X} \\
  \cmidrule(lr){2-4}\cmidrule(lr){5-7}
  Workload & Non-dec. & Cert. & Best & Non-dec. & Cert. & Best \\
  \midrule
  Chat, one stream & 0\% & 2.3 & 2.3 & 0\% & 3.3 & 3.3 \\
  Chat, 64 streams & 13\% & 6.3 & 4.6 & 13\% & 7.0 & 5.1 \\
  RL rollouts, batch 256 & 2\% & 9.8 & 5.9 & 3\% & 8.8 & 5.1 \\
  RL step, batch 64 & 17\% & 5.1 & 3.5 & 29\% & 5.7 & 4.0 \\
  RL step, batch 256 & 45\% & 10.5 & 5.7 & 53\% & 7.7 & 3.9 \\
  \bottomrule
\end{tabular}

\end{table}

Our baseline is exact accumulation, which, like certified rounding, guarantees the same bits without sharing kernels. We also report the vendor BF16 GEMM, which does not, to show the cost relative to today's kernels, and matched kernels, to separate the certificate's own cost from our kernel engineering. We time both instances on the layer-15 weights of each layer type with $M$ distinct real rows, against the vendor BF16 GEMM (cuBLAS, hipBLASLt) and matched Triton kernels with the same tiles that accumulate normally (\cref{fig:cost}). Each time is the median of 10 to 20 calls with the last-level cache flushed, measured on the GPU without Python's kernel-launch overhead. The exact tier is not timed: no output reached it in small-batch decoding, and the most it received in any matrix multiplication was 70 of the 525 million outputs of the LM head at 4{,}096 rows. Ratios for a range of $M$ are medians over the layer shapes and the values of $M$ in that range. In small-batch decoding ($M \le 8$), certification costs 1.6$\times$ (H100) and 2.2$\times$ (MI300X) the matched kernels, and 2.1$\times$ and 3.9$\times$ the vendor GEMM. As $M$ grows, the FP32-first instance's per-chunk vector work dominates, as the cost model predicts (\cref{sec:cost-model}). In prefill ($M \ge 512$) it costs 5.5$\times$ and 6.3$\times$ the matched kernels, and recomputation accounts for 21\% and 38\% of its time. On both GPUs, whose FP64 matrix throughput is high, the FP64-first instance is faster from $M = 64$ on, in 24 of 25 cases per GPU, so choosing the faster instance per matrix multiplication costs 2.1--3.9$\times$ the vendor GEMM in decoding, 5.3--7.0$\times$ in batched decoding ($M = 64$ and 256), and 6.3--13.7$\times$ in prefill. With $\kc = 64$, the FP32-first kernel's prefill time halves, but far more outputs are left for recomputation (\cref{sec:eval-flags}). Exact accumulation produces the same bits: the outputs of our integer long-accumulator kernel, with 16 limbs of 32 bits per output and split $K$, match the certified ones in every case. It is 15--24$\times$ slower than the vendor GEMM in small-batch decoding and 446--1{,}940$\times$ slower in prefill. Compared with the faster certified instance, it is 6--7$\times$ slower in decoding and 40--144$\times$ slower with 64 or more rows. On H100, where we could run the published det-train kernel~\cite{dettrain2026} ($M \le 512$), our certified rounding is 33--239$\times$ faster than det-train, and our exact-accumulation kernel baseline is 1.7--2.4$\times$ faster. Weighted by workloads (\cref{tab:cost-workloads}), certifying the linear layers costs 2.3$\times$ (H100) and 3.3$\times$ (MI300X) the vendor GEMMs for single-stream chat, where decoding dominates, and 5.7$\times$ and 3.9$\times$ for an RL step with 256 rollouts when each matrix multiplication uses the faster instance.

\paragraph{End to end.} Only the forward passes whose results must agree need certified rounding: in RL, the rollouts and the trainer's forward pass, but not its backward pass. Everything else runs at its usual speed, so the whole workload slows down less than its linear layers (Amdahl's law). We profiled vLLM and the trainer (Hugging Face Transformers) on single-stream chat and the RL workloads of \cref{tab:cost-workloads}, against the GEMMs vLLM actually runs. These take 22--34\% less time than the separate vendor GEMMs above, because vLLM fuses the q, k, and v projections and the gate and up projections and, on MI300X, decodes with its own kernels. Certified kernels can fuse projections too, since the specification fixes each output however the projections are grouped, but our prototype does not. The linear layers take 24--46\% of the time of an RL step, which includes the trainer's backward pass, 38--62\% of RL rollouts, and 81--84\% of single-stream chat. With our certified kernels in their place and the faster instance per matrix multiplication, an RL step takes 2.9--3.3$\times$ as long, RL rollouts 3.3--4.0$\times$, and single-stream chat 3.0$\times$ (H100) and 4.2$\times$ (MI300X). In small-batch decoding, which dominates single-stream chat, the certificate itself costs 1.6$\times$ (H100) and 2.2$\times$ (MI300X) the matched kernels. The rest of the factor comes from our Triton kernels, which are slower than vLLM's even without the certificate. These estimates leave attention and the elementwise operations at vLLM's speed. For comparison, batch-invariant inference, which makes results independent of the batch within one engine on one GPU type, is reported to take 1.2--1.6$\times$ as long as normal inference~\cite{he2025defeating,sglang2025deterministic}, and exact accumulation, which gives the same bits, is 6--144$\times$ slower than certified rounding on the linear layers.

\subsection{Whole Model and RL Rollouts}
\label{sec:eval-stretch}

\paragraph{Whole model.} We ran the whole model from token IDs on the first 128 tokens of the 20 prompts of \cref{sec:eval-setup} on each GPU. At every rounding point of every token, 906 per token (\cref{tab:rounding-points}), the value equals the correct rounding of its operation, computed exactly from the same inputs. Batches of 1 and 8 sequences and one or two split sums give the same bits at every rounding point, and so do four ways of feeding the tokens of 5 of the prompts: all at once, in chunks of 32, one per step, and one per step with inference-like settings (two split sums, and attention split into four parts over key tiles of 16). H100 and MI300X agree on all 2,319,360 hashes, one per prompt, position, and rounding point. With real tensor parallelism of degree 2, on two MI300X and on two H100, every rounding point equals its single-GPU value, for all 20 prompts and for token-by-token decoding of one of them, and the two vendors agree on all 2,319,360 hashes.

\paragraph{RL rollouts.} We generated rollouts on MI300X and rescored them on H100, as an RL trainer does. For each of the first 10 GSM8K questions of \cref{sec:bg-why}, we decoded one greedy and one sampled response (temperature 1, at most 512 new tokens) token by token with the key-value cache. Two MI300X each decoded their unfinished responses in one batch, at first 8 on one GPU and 12 on the other. The trainer then ran one full-sequence pass per response on H100, so the two sides differ in vendor, batch, and decoding mode. All 3,584 log-probabilities are identical, and so is every rounding point that both sides computed (4,040,760 hashes). Drawing each token again from the trainer's logits with the same random numbers gives the same token everywhere. On the same questions, vLLM and Hugging Face, even on the same GPU, assign different log-probabilities to 93--96\% of the tokens. The GPU certified 3,583 of the 3,584 log-probabilities, and the exact CPU reference decided the remaining one, with the same result on both machines. The sampler's FP64 certificate decided all 1,901 sampled tokens. The check is small because our implementation runs at reference speed: the rollouts took 3.6--3.7 hours per GPU and the trainer's pass 81 minutes.

\section{Related Work}
\label{sec:related}

\paragraph{Deterministic LLM inference by fixing the order.} Batch-invariant kernels make each request's result independent of its batch by fixing the reduction order per output~\cite{he2025defeating,sglang2025deterministic}. Tensor-parallel-invariant kernels extend this across tensor-parallel degrees and align an inference engine with a trainer by sharing kernels~\cite{zhang2025tbik}. DeepSeek-V4 builds a batch-invariant, deterministic training and inference stack with its own matrix-multiplication library~\cite{deepseek2026v4}, and LLM-42 verifies fast decoding against a deterministic path and rolls back on mismatch~\cite{gond2026llm42}. Vosti specifies deterministic inference as bitwise-identical logits across executions with a fixed model, deployment configuration, prompt, and initial sampler state. It proves this property for its engine's scheduler and KV cache, and an analyzer for Triton kernels proves that the outputs of selected kernels are bitwise equal across batches, query lengths, and KV-cache layouts~\cite{qin2026vosti}. For kernels written by LLM agents, acceptance checks that combine static dependency analysis with bitwise tests across batches raise the batch-invariance pass rate from 67.6\% to 91.9\%~\cite{bao2026god}. Reproducible operator libraries fix the order across hardware: RepOps for refereed delegation~\cite{arun2025verde}, RepDL, which combines correctly rounded basic operations with a fixed order for reductions~\cite{xie2025repdl}, and ReproFuse, which obtains bitwise-identical linear layers across NVIDIA GPU generations~\cite{cooper2026reprofuse}. Yang et al.\ describe the reduction order of GPU kernels with a descriptor, rebuild cuBLAS bit for bit in Triton, and check bitwise equivalence of compiled kernels statically for NVIDIA and AMD instruction sets~\cite{yang2026taming}. Commercial systems offer bit-exact inference by running one engine everywhere~\cite{alves2026eigenai,wick2026idemcore}. Idemcore reports the same bits on x86 CPUs, an ARM phone, NVIDIA GPUs, and an AMD Instinct MI350X, with a digest of its output at every position, and its engine is closed~\cite{wick2026idemcore,idemcore2026verifier}. All of these make components agree by giving them the same operation sequence. An exact integer inference path is reproducible across CPUs and GPUs because it converts the model to integer arithmetic~\cite{karim2026exact}. Correctly rounded inference instead fixes the result of today's floating-point model: implementations may differ in every respect except the specification, and a fixed order becomes one of many ways to comply, not a requirement. With our specification, an inference engine and a trainer, a model host and its auditor, or a framework and a new kernel can agree without running the same engine.

\paragraph{Reproducing another implementation's arithmetic.} Hawkeye reverse-engineers the arithmetic of NVIDIA tensor cores and reproduces matrix multiplications bit for bit on a CPU, so that an auditor who knows the GPU can re-execute a computation exactly~\cite{badash2026hawkeye}. Cankaya extends emulation to whole inference stacks across NVIDIA GPU generations, given a record of the hardware, software versions, and batch sizes~\cite{cankaya2026bitexact}. Bit-accurate models of tensor cores and matrix cores~\cite{fasi2021numerical,khattak2025tensorcores,xie2025mmasim} make such emulation possible. Emulation preserves today's kernels but requires the verifier to know and model exactly what the prover ran. We use the same hardware models for a different purpose: to bound errors, so that any compliant implementation, whatever it ran, produces the same result.

\paragraph{Higher precision.} LayerCast computes in FP32 while storing weights in BF16~\cite{yuan2025understanding}, HEAL keeps extra precision at kernel boundaries~\cite{zhu2026heal}, and FP16 training narrows the gap between RL engines~\cite{qi2025fp16}. For cross-vendor mismatch, upcasting to FP32 reduces a dense model's logit error by 43\% at three times the runtime, while bitwise equality barely changes~\cite{fuadi2026crova}. Recomputing the LM head in FP32 when the margin between the two largest logits is below a threshold raises exact agreement between BF16 and FP16 greedy outputs by 12 to 36 percentage points, depending on the GPU, at batch sizes up to 4~\cite{du2026greedy}. These approaches reduce the frequency of disagreements without guaranteeing agreement. Certified rounding uses extra precision only for the outputs whose rounding cannot be certified.

\paragraph{Tolerance-based verification.} TOPLOC~\cite{ong2025toploc}, TAO~\cite{yao2025tao}, and DiFR~\cite{karvonen2025difr} verify inference up to calibrated tolerances. Tolerant per-layer checks do not compose, which an adversary can exploit~\cite{zamir2026note}. Correctly rounded inference gives verification an exact target.

\paragraph{Exact and correctly rounded summation.} Long accumulators~\cite{kulisch2013computer}, ExBLAS~\cite{collange2015numerical,iakymchuk2015reproducible}, binned reproducible summation~\cite{demmel2015parallel,ahrens2020algorithms}, error-free transformations~\cite{ogita2005accurate,ozaki2012error}, and Ozaki-scheme matrix multiplication on tensor cores~\cite{mukunoki2020dgemm,ozaki2025scheme2} provide reproducible or correctly rounded linear algebra, mostly for FP64 and at considerable cost. det-train applies exact accumulation to deep-learning determinism~\cite{dettrain2026}. The strategy of computing an approximation first and refining only when its rounding is uncertain goes back to Ziv~\cite{ziv1991fast} and has been applied to dot products~\cite{johansson2019faster}. Our contribution is to show that BF16 inference is an unusually favorable setting for this strategy, to obtain rigorous bounds that hold on real matrix units, and to restructure the tensor-core computation so that those bounds are tight.

\paragraph{Softmax arithmetic.} Online softmax~\cite{milakov2018online} enables streaming attention~\cite{dao2022flashattention}. Base-2 softmax with an integer maximum has been used to simplify normalization in hardware~\cite{stevens2021softermax,ulhaq2026shift}. We use the same formulation for a different purpose: to make the BF16 rounding of probabilities, and hence attention outputs, independent of tiling.

\section{Discussion and Limitations}
\label{sec:discussion}

\paragraph{Where certified rounding fits today.} Without making every component run the same kernels, the usual alternative to certified rounding is exact computation, and our exact-accumulation kernel is 6--144$\times$ slower than certified rounding on the linear layers. Higher precision does not give the same guarantee: upcasting to FP32, at three times the runtime, barely changes bitwise equality across vendors~\cite{fuadi2026crova}. We estimate that, with our prototype kernels, certifying the linear layers makes an RL step take about 3$\times$ as long end to end, and single-stream chat 3--4$\times$ (\cref{sec:eval-cost}). That is already practical where bit-identical results matter more than speed. Kernels, compilers, and accelerators can be tested against a reference without tolerances, so that any difference points to a bug. An auditor can reproduce a computation exactly with an implementation of its own, and results stay the same across software updates and new hardware that keep to the specification. In RL, the trainer computes exactly the same log-probabilities as the rollout engine, even with the rollouts on one vendor's GPUs and the trainer on another's (\cref{sec:eval-stretch}). Serving needs faster kernels, and in small-batch decoding much of the gap is engineering: the certificate itself costs 1.6--2.2$\times$ the same kernel without it, and the rest comes from our prototype, whose kernels are slower than vLLM's even without the certificate, run recomputation as separate kernels, and do not fuse projections, which the specification allows. At larger batch sizes, most of the cost is the certificate's vector work or the lower FP64 throughput, which hardware support would reduce most.

\paragraph{Cost and hardware trends.} Which instance is cheaper depends on the hardware. Our exact-accumulation baseline uses a long accumulator. Exact methods that run on integer tensor cores, such as Ozaki-style splitting~\cite{mukunoki2020dgemm,ozaki2025scheme2}, may narrow the gap to certified rounding, but we did not evaluate them. The FP32-first fast path keeps tensor-core arithmetic, so its cost does not depend on FP64 throughput except through the small fraction of recomputed outputs. It is the only practical instance on GPUs whose FP64 throughput is a small fraction of their BF16 throughput, a gap that recent GPUs designed for AI widen: NVIDIA lists 10 TFLOPS of FP64 for an HGX system with eight B300 GPUs, against 296 TFLOPS with eight B200 GPUs, at the same BF16 throughput~\cite{nvidia2026hgx}. The FP64-first instance costs about the ratio of BF16 to FP64 matrix throughput, which is small on HPC GPUs such as H100 and MI300X. Because both instances are compliant, an implementation can follow these trends per matrix multiplication without coordinating with any other component. The FP32-first instance's cost is dominated by vector-unit bookkeeping in compute-bound prefill, which grows with the ratio of tensor-core to vector throughput, and by re-reading weights for flagged outputs in memory-bound decoding at larger batch sizes. Both shrink with tighter bounds. For example, a block whose products span few binades incurs no alignment error. Hardware support would help most: a matrix instruction that reported, alongside its result, whether any bits were truncated would let most chunks be proven exact.

\paragraph{Why not plain FP64?} On the linear layers, plain FP64 rounded once to BF16 was right on every output we computed (\cref{sec:eval-agree}), but nothing guarantees it: on constructed ties and cancellations it misrounds, and two GPUs, batch compositions, or split sums then disagree. On log-probabilities it fails on real data, and its result depends on the formula and on the GPU (\cref{sec:eval-agree}). So plain FP64 is not a specification. An auditor who demands bitwise equality, or a training system that compares billions of outputs at every step, needs the guarantee. The certificate supplies it for about five exact recomputations per million outputs.

\paragraph{The specification must be shared.} \Cref{prop:bitidentical} requires that all components use the same compute graph, formats, and rounding points. Codebases that implement ``the same model'' often differ in exactly these respects, for example in where a normalization weight is applied relative to a BF16 rounding, or in whether attention scores are rounded to BF16. We suggest distributing the specification with the model weights, as an executable reference against which engines can be checked layer by layer.

\paragraph{Scope of this paper.} Attention is specified, analyzed, and implemented at reference speed. A fast kernel is future work. The whole model also runs at reference speed, which kept the RL rollout check to 20 responses. The whole model is a reference implementation: its certificates and fallbacks run as separate, unfused operations, so that every rounding point can be checked against exact computation. Its speed is not the method's cost. By our per-matrix timings on MI300X, the fused prototype of \cref{sec:eval-cost} runs one decoding step's linear layers in about 20 ms instead of about 5 s, and a fast certified attention kernel remains to be built. Split sums are evaluated on one GPU by simulating the partitions and on two GPUs of each vendor with real tensor parallelism of degree 2. Communication cost at larger scale is left to future work. We evaluate two GPU architectures from two vendors, and each new architecture requires validating the hardware model. Our evaluation uses Llama~3.1, but certified rounding applies to the matrix multiplications of any dense transformer. Mixture-of-experts models add routing, which can be specified in the same way as long as it does not depend on the batch (\cref{sec:spec-free}). Extending the specification to FP8 inference means also specifying its quantization scales and modeling its matrix instructions. We measured attention on sequences of up to 4{,}096 tokens and leave longer reasoning traces to future work. We do not report production-optimized kernels or end-to-end serving throughput. The trainer side of our measurement of today's disagreement (\cref{sec:bg-why}) is Hugging Face Transformers with these settings. Trainers that use other attention kernels, pack sequences, compute log-probabilities in fused kernels, or are built on Megatron-LM~\cite{shoeybi2019megatron} with its own kernels and tensor-parallel layouts compute differently, and we did not measure how far they disagree with vLLM. The same holds for other inference engines, such as SGLang.

\paragraph{Non-numerical sources of disagreement.} Different sampling or log-probability code, temperature handling, quantized key-value caches, batch-dependent quantization scales, routing capacity limits in mixture-of-experts models, and tokenization differences all cause disagreement that no numerical method removes. They must be fixed or specified separately.

\paragraph{What certified rounding does not provide.} Correct rounding makes each stored value as accurate as its format allows, but it does not make BF16 inference more accurate than BF16. Approaches that raise precision address a different goal. Certified rounding also does not by itself prove to a third party that a computation was performed. It makes re-execution exact, which verification protocols can build on.

\paragraph{Implications for proof systems.} With one admissible value per output, a proof that an output is correct reduces to exact integer arithmetic for the dot product and a range check for the rounding, instead of emulating every floating-point operation~\cite{garg2022succinct} or relaxing to tolerances. We leave a cost analysis to future work.

\section{Conclusion}
\label{sec:conclusion}

An RL trainer and its rollout engine, a model host and its auditor, or a framework and a new kernel should compute the same function, but they disagree because each implementation rounds the same mathematics differently. Existing remedies make every component perform the same operations, which ties agreement to one implementation. We proposed specifying the result instead: correctly rounded inference, under which any two compliant implementations produce the same bits, whatever their kernels, batching, parallelism, or GPU. Certified rounding meets this specification while keeping today's tensor-core arithmetic for almost every output: compensated per-instruction accumulation and a validated hardware model yield bounds tight enough that only a small fraction of outputs must be recomputed. The same certificate applies to FP64 computation, and the two instances can be mixed per matrix multiplication without changing any output. Most other operations are single IEEE operations and stay unchanged. For attention, keeping the running maximum as an integer power of two makes FlashAttention's BF16 probabilities independent of tiling, so the same certification applies to the operator whose rounding points today move with the implementation.

In our whole-model runs of Llama-3.1-8B-Instruct, every stored value, at 906 rounding points per token, equals the correct rounding of its operation on both NVIDIA H100 and AMD MI300X. The model gives the same bits on both GPUs and across batch sizes, split sums, tensor-parallel degrees, and decoding modes, and RL rollouts generated on MI300X and rescored on H100 agree on all 3,584 log-probabilities, while vLLM and Hugging Face differ on 93--96\% of the tokens for the same questions. Every linear layer is bit-identical across NVIDIA and AMD GPUs, batch compositions, split sums, chunk sizes, and two implementations that share no arithmetic code, in $2.5\times10^{10}$ comparisons, while production kernels are not. Certified rounding recomputes 2--8\% of the linear-layer outputs and is 6--144$\times$ faster than exact accumulation, which gives the same bits. In small-batch decoding it costs 1.6--2.2$\times$ a matched kernel.

Next steps for Certunda are production kernels that overlap the certificate's vector work with the matrix units or use hardware support for it, integration into inference engines, and RL training across heterogeneous systems. Our results show that independent implementations can agree bit for bit by sharing a specification instead of kernels, at a cost that is already practical where agreement matters more than speed.

\begin{acks}
We would like to thank Jay Dawani, Eyal Susser, Tommy Hoffner, Anthony Kostal-Vazquez, Amirhossein Pashaeehir, and Alexandru Plesco for valuable discussions.
\end{acks}

\appendix
\section{Proofs}
\label[appendix]{app:proofs}

Throughout, $\gamma_k(u) = ku/(1-ku)$, $\Ex(v) = \lfloor \log_2|v| \rfloor + 1$ for $v \ne 0$ and $2^{\Ex(0)} = 0$, and all bounds are evaluated in FP64 and multiplied by $1 + 2^{-30}$ before use, which covers the few roundings made while evaluating them.

\paragraph{Proof of \cref{lem:tree}.} In any summation tree, each $p_i$ passes through at most $n-1$ additions, so $\shat = \sum_i p_i \prod_{j \in \mathcal{P}_i} (1 + \delta_j)$ with $|\delta_j| \le u$ and $|\mathcal{P}_i| \le n - 1$. Each product deviates from $1$ by at most $\gamma_{n-1}(u)$~\cite[Lemma~3.1]{higham2002accuracy}, which gives \cref{eq:tree}. Truncation toward zero satisfies the same model with $|\delta| < 2u$.

\paragraph{Proof of \cref{lem:block}.} Let $e = e_T$. Truncating a term $t$ to multiples of $2^{e-w}$ changes it by less than $2^{e-w}$, so the exact sum $\sigma'$ of the truncated terms satisfies $|\sigma' - \sum_{t \in T} t| < |T|\, 2^{e - w}$. If $|\sigma'| \ge 2^{-126}$, truncating $\sigma'$ to a 24-bit significand toward zero preserves its binade, so $\Ex(o) = \Ex(\sigma')$ and $|o - \sigma'| < 2^{\Ex(o) - 24}$. If $|\sigma'| < 2^{-126}$, the result is subnormal or flushed to zero and $|o - \sigma'| < 2^{-126}$. Adding the two parts gives \cref{eq:block}.

\paragraph{Alignment by exponent sums.} Both GPUs align a block's terms by the sums of their inputs' exponents rather than by the terms' leading bits, and count a subnormal value's exponent as $-126$ (\cref{app:validation}). For normal values the reference exponent is then below $e_T$, so no term loses more than \cref{ass:hw} allows. When a subnormal input or accumulator sets the reference, every term loses less than $2^{1-w} \cdot 2^{-126} \max\{1, A_j, B_j\}$, so the at most $\kc + c$ terms of a chunk together lose less than the term $\kc\, 2^{-126} (1 + A_j + B_j)$ that our bounds add for flushed inputs (neither GPU flushes).

\paragraph{Proof of \cref{cor:chunk}.} Let $o_0 = 0$ and let $o_t$ be the output of block $t$, whose products are those of block $t$ and whose accumulator is $o_{t-1}$. Writing $\varepsilon_t = o_t - (o_{t-1} + \sum_{i \in \text{block } t} p_i)$, the sum telescopes: $P_j - s_j = o_c - s_j = \sum_{t=1}^{c} \varepsilon_t$. Every product satisfies $|p_i| \le A_j B_j = \Pmax_j$, and $2^{\Ex(v)} \le 2|v|$.

We first show $|o_t| \le t\, b\, \Pmax_j\, \rho$ by induction. If it holds for all $s < t$, \cref{lem:block} gives $|\varepsilon_s| \le \kappa\, s\, b\, \Pmax_j\, \rho + 2^{-126}$ with $\kappa = (b+1)\,2^{1-w} + 2^{-23}$ for $s < t$, and the same bound for $s = t$ up to a factor $1/(1 - 2^{-23})$ that accounts for $|o_t|$ appearing in its own truncation term. Summing, $|o_t| \le t\, b\, \Pmax_j \bigl[1 + \kappa \rho\, (t+1)/2\, (1 - 2^{-23})^{-1}\bigr] + t\, 2^{-126}$. For $w \ge 22$ and $b\,c = \kc \le 128$, $\kappa\,(c+1)/2 < 10^{-4}$, so the bracket is below $\rho = 1 + 2^{-12}$, and the $2^{-126}$ terms are absorbed when $b\,\Pmax_j \ge 2^{-100}$. This proves the claim.

Since $\Ex$ is nondecreasing in $|v|$, the term exponent of block $t$ is at most $\Ex(\max\{(t-1)\, b\, \Pmax_j \rho, \Pmax_j\})$, block $t$ has $n_t$ terms, and its output exponent is at most $\Ex(O_t)$, with $O_c = P_j$ observed. Applying \cref{lem:block} to each block and summing gives \cref{eq:chunk}.

\paragraph{Proof of \cref{eq:chunk-pa}.} MI300X computes Algorithm~10 of~\cite{xie2025mmasim} with 24 fraction bits (\cref{app:validation}); let $w \le 25$. Consider block $t$ with incoming accumulator $a = o_{t-1}$, largest product exponent sum $e$, and $e_a = \max\{\lfloor \log_2 |a| \rfloor, -126\}$ ($-126$ if $a = 0$). Every product's exponent sum is at most $e(A_j) + e(B_j)$, so $2^{e - 24} \le q_j = 2^{e(A_j) + e(B_j) + 1 - w}$. We charge each rounding of the block to a term of \cref{eq:chunk-pa}.
(i)~Each of the at most $b$ products loses less than $2^{e-24} \le q_j$ when truncated toward zero, and their exact sum $T$ satisfies $|T| < b\, 2^{e+2} = 2^{e+5}$.
(ii)~The accumulator is rounded down to a multiple of $2^{\max\{e, e_a\} - 24}$. If $e_a \le e$, it loses less than $q_j$: with (i), these are the $n_t$ terms ($a = 0$ for $t = 1$). If $e_a > e$, the grid is finer than the spacing of FP32 values near $a$, and $a$ loses nothing.
(iii)~$T$ is rounded down to a multiple of $2^{\max\{e, e_a\} - 32}$. If $e_a \le e + 8$, $T$ is already a multiple of $2^{\max\{e, e_a\} - 32}$. Otherwise, if $a$ is normal, $|T| < 2^{e_a - 4}$, so the sum $\sigma$ of the two parts exceeds $2^{e_a - 1}$ in magnitude, and step (iv) rounds down to a grid of at least $2^{e_a - 32}$ that contains $a$: rounding $T$ first does not change the result. If $a$ is subnormal, $T$ loses less than $2^{-158}$.
(iv)~Rounding $\sigma$ down to 32 significant bits loses less than $2^{\Ex(\sigma) - 32}$, and (v)~rounding to nearest FP32 at most $2^{\Ex(o_t) - 25}$. Neither step moves a value below the power of two under it, so $\Ex(\sigma) \le \Ex(o_t)$ if $|\sigma| \ge 2^{-126}$. Below $2^{-126}$, where step (iv) uses the fixed grid $2^{-157}$, steps (iii)--(v) together lose less than $2^{-126}$, and so does step (iii) for a subnormal $a$ otherwise.
Summing, the block's error is at most $n_t q_j + 2^{\Ex(o_t) - 25} + 2^{\Ex(o_t) - 32} + 2^{-126}$. It remains to show $|o_t| \le O_t$ for $t < c$. Only steps (ii)--(v) can increase a magnitude: (ii) by less than $q_j$, (iv) and (v) by factors of at most $1 + 2^{-31}$ and $1 + 2^{-24}$, and (iii)--(v) by less than $2^{-149}$ in total where (iii) acts on a subnormal $a$ or the sum is below $2^{-126}$. Hence $|o_t| \le t\,(b\,\Pmax_j + (b+1)\,q_j + 2^{-149})\,(1 + 2^{-23})^t$. Outside the trivial case, at most one of $A_j$ and $B_j$ is subnormal, so $q_j \le 2^{8-w}\, \Pmax_j$ and $2^{-149} < 2^{-45}\, \Pmax_j$, and $(b+1)\, 2^{8-w}/b + c\, 2^{-22} \le 2^{-13}$, which holds for $b = 8$, $w \ge 22$, and $\kc \le 128$, leaves room below $\rho - 1 = 2^{-12}$ for the $2^{-149}$ terms and gives $|o_t| \le t\, b\, \Pmax_j\, \rho$.

\paragraph{A valid worst-case bound for chained accumulation.} Today's kernels accumulate $n$ products in $c = \lceil n/b \rceil$ blocks of \cref{ass:hw} chained through one FP32 accumulator that starts at zero. Let $S \ge \sum_i |p_i|$, $\kappa = (b+1)\, 2^{1-w} + 2^{-23}$, and $\rho' = 1/(1 - 2c\kappa)$. If $c\kappa \le 1/4$ and $S \ge 2^{-100}$, then
\begin{equation*}
  |\shat - s| \le c \bigl[ (b+1)\, 2^{\Ex(S \rho') - w} + 2^{\Ex(S \rho') - 24} + 2^{-126} \bigr].
\end{equation*}
By induction, every accumulator satisfies $|o_t| \le S \rho'$, so every term of every block is at most $S \rho'$ in magnitude, and applying \cref{lem:block} to each block and summing gives the bound. Per product it is at most about $2S\,[(b+1)\, 2^{-w} + 2^{-24}]/b$: 0.6 times \cref{eq:tree} with $2u$ for $H(16, 25)$. With $H(8, 24)$ the bound also holds on MI300X, whose block errors are at most those of \cref{lem:block} (steps (i)--(v) above), but it charges every block an alignment error relative to the running sum, which MI300X does not incur. For products-aligned blocks, steps (i)--(v) give instead, with $q_t = 2^{e(A_t) + e(B_t) + 1 - w}$ for the maxima $A_t$ and $B_t$ of the two operands in block $t$, $G = \sum_t (b+1)\, q_t$, $\delta = 2^{-24}(1 + 2^{-7})$, and $M = (S + G + c\, 2^{-126}) / (1 - c\,\delta)$,
\begin{equation*}
  |\shat - s| \le G + c \bigl[ 2^{\Ex(M) - 25} + 2^{\Ex(M) - 32} + 2^{-126} \bigr]
\end{equation*}
for $c\,\delta \le 1/4$: each block's error is at most $(b+1)\, q_t + 2^{-126} + \delta\, |o_t|$, and induction gives $|o_t| \le M$. \Cref{tab:flags,tab:sim} use these bounds for the worst-case column, $H(16, 25)$ on H100 and the products-aligned bound with $w = 24$ on MI300X, and \cref{tab:attn-real,tab:sim-attn} use them for today's output sums. Both add $n\, 2^{-126} (1 + A + B)$ for flushed inputs.

\paragraph{Proof of \cref{thm:enclosure}.} Let $C = \sum_j P_j$, and let $\sigma$ and $\tau$ be the final values of $hi$ and $lo$. TwoSum is error-free in round-to-nearest arithmetic without overflow (also with gradual underflow), so $C = \sigma + \sum_j q_j$, where $q_j$ are the computed errors. Ogita, Rump, and Oishi show $\sum_j |q_j| \le \gamma_{m-1}(\uS) \sum_j |P_j|$ and $|\tau - \sum_j q_j| \le \gamma_{m-2}(\uS) \sum_j |q_j|$~\cite{ogita2005accurate}, hence $|\sigma + \tau - C| \le \gamma^2 \Sigma_P$ with $\gamma = \gamma_{m-1}(\uS)$. The FP64 evaluation $r = \mathrm{fl}(\sigma + \tau)$ adds at most $\uD |\sigma + \tau| \le \uS |r| / (1 - \uS)$. Therefore $|r - C| \le \beta_{\mathrm{comb}}$, and $|C - s| \le \sum_j |P_j - s_j| \le \sum_j \beta_j$.

\paragraph{Proof of \cref{prop:split}.} $|R - \sum_g r_g| \le \gamma_{G-1}(\uD) \sum_g |r_g|$ by \cref{lem:tree}, and $|\sum_g r_g - s| \le \sum_g \beta_g$ by the triangle inequality.

\paragraph{Proof of \cref{lem:rsqrt}.} Both sides are positive, so $1/\sqrt{t} > m \iff 1 > m \sqrt{t} \iff 1 > m^2 t$. For FP32 $t$ and a midpoint $m$ between adjacent FP32 values, $m^2 t$ is a dyadic rational whose exact value needs at most about 75 bits, so the test is a short integer computation. Equality $m^2 t = 1$ would make $m$ a power of two, which a midpoint is not, so the test never ties.

\paragraph{Proof of \cref{lem:logprob}.} Suppose $\ell_t - \ln \sum_j e^{\ell_j} = q$ with $q$ rational. Then $\sum_j e^{\ell_j} - e^{\ell_t - q} = 0$. Group equal logits into classes $G$ with values $a_G$ and sizes $n_G \ge 1$. All exponents are rational, hence algebraic. If $\ell_t - q$ differs from every $a_G$, the relation $\sum_G n_G e^{a_G} - e^{\ell_t - q} = 0$ has distinct algebraic exponents and nonzero integer coefficients, contradicting the Lindemann--Weierstrass theorem~\cite{baker1975transcendental}. Otherwise $\ell_t - q = a_{G^*}$ for one class, and the relation becomes $(n_{G^*} - 1) e^{a_{G^*}} + \sum_{G \ne G^*} n_G e^{a_G} = 0$, which by the same theorem forces $n_{G^*} = 1$ and no other classes, i.e., $V = 1$. Hence the value is irrational, and every FP32 rounding boundary, being rational, differs from it.

\paragraph{Proof of \cref{lem:scale}.} Values with an 8-bit significand and no exponent limit are $\pm \mu \cdot 2^{e}$ with an 8-bit significand $\mu$ and any integer $e$. Multiplying by $2^{-M}$ maps this set onto itself and preserves order, midpoints, and the parity of significands, so $\RN^{*}_{\mathrm{bf16}}(2^{-M} x) = 2^{-M}\, \RN^{*}_{\mathrm{bf16}}(x)$ for all $x > 0$. In BF16's normal range, $\RNbf$ and $\RN^{*}_{\mathrm{bf16}}$ agree, which gives the lemma.

\paragraph{Proof of \cref{lem:noboundary}.} A midpoint between adjacent BF16 values is $\mu \cdot 2^{e}$ with an odd integer $\mu$ satisfying $2^{8} < \mu < 2^{9}$. If $t$ is an integer, $2^t$ is a power of two and has $\mu = 1$, so it is not a midpoint. Otherwise write $t = a/2^k$ with $a$ odd and $k \ge 1$. If $2^{t}$ were rational, say $r$, then $r^{2^k} = 2^{a}$, and unique factorization forces $r = 2^{s}$ with $s \cdot 2^k = a$, contradicting that $a$ is odd. So $2^t$ is irrational and cannot equal any midpoint.

\paragraph{Proof of \cref{prop:attn}.} For $D > 0$, $N/D$ is increasing in $N$ and monotone in $D$ (decreasing if $N \ge 0$, increasing if $N < 0$). Its extreme values over the box $[N_\ell, N_h] \times [D_\ell, D_h]$ are therefore attained at corners.

\begin{table}[t]
  \centering
  \caption{Synthetic inputs: outputs left uncertified (flagged) by each bound. For reference, the FP32 result of today's chained accumulation itself rounds to the wrong BF16 value for 0.25\% of outputs on H100 (0.02--0.04\% on MI300X). Each range spans the inputs without and with the scaled channel.}
  \label{tab:sim}
  \footnotesize
  {%
  \begin{tabularx}{\columnwidth}{@{}Xrr@{}}
    \toprule
    Bound & H100 & MI300X \\
    \midrule
    Worst-case chained bound (\cref{app:proofs}), today's chained accumulation & 95.7--99.9\% & 40.6--53.3\% \\
    Compensated, $\kc = 16$, the bounds of \cref{tab:hw-params} & 1.8--2.5\% & 3.2--4.1\% \\
    Compensated, $\kc = 64$, the same bounds & 38.5--41.4\% & 11.1--12.1\% \\
    \bottomrule
  \end{tabularx}}
\end{table}

\begin{table*}[t]
  \centering
  \caption{Synthetic simulation of attention: probabilities whose BF16 rounding is uncertified, and output components (and query rows) left uncertified, with today's accumulation and with compensated per-instruction accumulation (H100, 500 trials per column). Keys effectively attended: the exponential of the attention entropy, the median over trials.}
  \label{tab:sim-attn}
  \footnotesize
  \begin{tabularx}{\columnwidth}{@{}Xcccc@{}}
  \toprule
  Keys effectively attended & 963 & 629 & 164 & 11 \\
  \midrule
  Probabilities, today's scores & 3.43\% & 9.46\% & 18.97\% & 39.22\% \\
  Probabilities, compensated scores & 0.04\% & 0.10\% & 0.19\% & 0.42\% \\
  Outputs, today's $P \cdot V$ & 62.73\% & 56.47\% & 29.43\% & 12.42\% \\
  Outputs, compensated $P \cdot V$ & 1.13\% & 1.49\% & 1.35\% & 0.79\% \\
  Rows with any uncertified output & 77.40\% & 84.40\% & 80.40\% & 59.80\% \\
  \bottomrule
\end{tabularx}

\end{table*}

\begin{table*}[t]
  \centering
  \caption{Rounding points of Llama-3.1-8B-Instruct, each with its format, its specified result, and the Hugging Face operation that rounds at the same point. BF16$^{*}$: BF16's significand with an unbounded exponent; $\mathrm{rot}$: \texttt{rotate\_half}.}
  \label{tab:rounding-points}
  \footnotesize
  \begin{tabularx}{\textwidth}{@{}lllX@{}}
  \toprule
  Rounding point & Format & Specified result & Hugging Face (Transformers 4.57.5) \\
  \midrule
  \multicolumn{4}{@{}l}{\textit{Once per position}} \\
  \texttt{embed} & BF16 & embedding row (a copy) & \texttt{embed\_tokens(ids)} \\
  \texttt{rope.angle} & FP32 & $\RNfp(\mathit{pos} \cdot f_i)$ & \texttt{inv\_freq @ position\_ids} \\
  \texttt{rope.cos, rope.sin} & BF16 & $\RNbf(\cos\theta)$, $\RNbf(\sin\theta)$ & \texttt{emb.cos()}, \texttt{emb.sin()}, cast to BF16 \\
  \midrule
  \multicolumn{4}{@{}l}{\textit{Every RMSNorm (\texttt{attn\_norm} and \texttt{mlp\_norm} in each layer, \texttt{final\_norm} after the last)}} \\
  \texttt{\{attn,mlp,final\}\_norm.ms} & FP32 & $v = \RNfp(\sum_i x_i^2 / d)$ & \texttt{h.pow(2).mean(-1)} \\
  \texttt{\{attn,mlp,final\}\_norm.eps} & FP32 & $t = \RNfp(v + \varepsilon)$ & \texttt{variance + eps} \\
  \texttt{\{attn,mlp,final\}\_norm.rsqrt} & FP32 & $r = \RNfp(1/\sqrt{t})$ & \texttt{torch.rsqrt(t)} \\
  \texttt{\{attn,mlp,final\}\_norm.xr} & BF16 & $y = \RNbf(\RNfp(x\,r))$ & \texttt{(h * r).to(bf16)} \\
  \texttt{\{attn,mlp,final\}\_norm.out} & BF16 & $\RNbf(g\,y)$ & \texttt{weight * y} \\
  \midrule
  \multicolumn{4}{@{}l}{\textit{In each of the 32 layers}} \\
  \texttt{q, k, v} & BF16 & $\RNbf$(exact dot product) & \texttt{q\_proj}, \texttt{k\_proj}, \texttt{v\_proj} \\
  \texttt{rope.q\_a, rope.k\_a} & BF16 & $a = \RNbf(x \cos)$ & \texttt{q * cos} \\
  \texttt{rope.q\_b, rope.k\_b} & BF16 & $b = \RNbf(\mathrm{rot}(x) \sin)$ & \texttt{rotate\_half(q) * sin} \\
  \texttt{rope.q, rope.k} & BF16 & $\RNbf(a + b)$ & \texttt{q * cos + rotate\_half(q) * sin} \\
  \texttt{attn.p} & BF16$^{*}$ & $\RN^{*}_{\mathrm{bf16}}(2^{t_j})$ (\cref{def:attn-spec}) & inside the attention kernel \\
  \texttt{attn.out} & BF16 & $\RNbf(N/D)$ (\cref{def:attn-spec}) & \texttt{scaled\_dot\_product\_attention} \\
  \texttt{o\_proj} & BF16 & $\RNbf$(exact dot product) & \texttt{o\_proj} \\
  \texttt{resid1, resid2} & BF16 & $\RNbf(a + b)$ & \texttt{residual + hidden\_states} \\
  \texttt{gate, up} & BF16 & $\RNbf$(exact dot product) & \texttt{gate\_proj}, \texttt{up\_proj} \\
  \texttt{silu} & BF16 & $\RNbf(\mathrm{SiLU}(g))$ & \texttt{act\_fn(gate)} \\
  \texttt{mul} & BF16 & $\RNbf(s\,u)$ & \texttt{act\_fn(gate) * up} \\
  \texttt{down} & BF16 & $\RNbf$(exact dot product) & \texttt{down\_proj} \\
  \midrule
  \multicolumn{4}{@{}l}{\textit{After the last layer}} \\
  \texttt{lm\_head} & BF16 & $\RNbf$(exact dot product) & \texttt{lm\_head} \\
  \texttt{logprob} & FP32 & $\RNfp(\ell_t - \ln \sum_j e^{\ell_j})$ & \texttt{log\_softmax(logits.float())} \\
  \texttt{sample} & token & specified sampler (\cref{sec:impl}) & \texttt{argmax}, \texttt{multinomial} \\
  \bottomrule
\end{tabularx}

\end{table*}

\section{Validating the Hardware Model}
\label[appendix]{app:validation}

For each GPU and each matrix instruction used by the chunk kernel, targeted tests in the style of Hawkeye~\cite{badash2026hawkeye} determine: the block structure (which subsets of products and the accumulator are combined in one alignment step, found with cancelling pairs that neutralize a small probe term); the window width (the smallest probe that survives next to a large term); and truncation versus rounding (probes just above and below half a unit of the window). Randomized and adversarial tests then compare the hardware's chunk values with exact chunk sums: heavy cancellation, products spanning the full exponent range, sums constructed to fall near BF16 and FP32 rounding boundaries, and subnormal products.
The measured behavior agrees with MMA-Sim's models of these architectures~\cite{xie2025mmasim}. On H100, 16 products and the accumulator are aligned together, 25 bits after the binary point are kept, and both the aligned terms and the sum are truncated toward zero. On MI300X, the instructions compute Algorithm~10 of MMA-Sim: groups of 8 products are aligned without the accumulator, keep 24 bits after the binary point, and are truncated toward zero, while the accumulator and the group's sum are rounded down (the sum to 32 significant bits, on a fixed grid of $2^{-157}$ below $2^{-126}$, which probes of such sums confirm) and the result is rounded to nearest into FP32. Neither GPU flushes subnormal inputs, products, or outputs. The test counts and results are in \cref{sec:eval-bounds}. We characterized one unit of each GPU with one software stack, so a new GPU, matrix instruction, or compiler version requires repeating these tests, which takes under two minutes per GPU.

\section{Synthetic Inputs}
\label[appendix]{app:simulation}

To see how tight the bounds are on inputs other than real activations, we computed $65{,}536$ dot products of length $K = 4096$ with BF16-rounded Gaussian inputs (weights scaled by $0.02$), with and without one input channel scaled by $100$, on each GPU. \Cref{tab:sim} reports the fraction of outputs each bound leaves uncertified for rounding to BF16.

\Cref{tab:sim-attn} reports the corresponding simulation for attention (\cref{def:attn-spec}), with one query against 1{,}024 keys of head dimension 128, BF16-rounded Gaussian inputs, and the key scale varied to make attention more or less peaked. It uses H100's arithmetic and the certified bounds of \cref{sec:hw-model}: for today's sums, the chunk bound over the 128 products of a score and the chained bound over all keys of an output (\cref{app:proofs}).

\section{Rounding Points of Llama-3.1-8B-Instruct}
\label[appendix]{app:rounding-points}
\Cref{tab:rounding-points} lists every point at which the specification rounds: 906 per token from the token IDs to the logits, plus the attention probabilities, the log-probability, and the sampled token.

\end{document}